\pdfoutput=1
\documentclass{article}
\usepackage{iclr2027_conference,times}

\usepackage{hyperref}
\usepackage{url}

\usepackage[T1]{fontenc}
\usepackage[utf8]{inputenc}
\usepackage{microtype}
\usepackage[varqu]{inconsolata}   %

\usepackage{graphicx}
\graphicspath{{./}}

\usepackage{amsmath}
\usepackage{subcaption}
\usepackage{tikz}
\usepackage{booktabs}
\usepackage[normalem]{ulem}   %
\usepackage{listings}
\definecolor{promptgray}{gray}{0.93}
\lstdefinestyle{promptstyle}{
  basicstyle=\ttfamily\fontsize{8.5pt}{9.5pt}\selectfont,
  backgroundcolor=\color{promptgray},
  frame=single,
  framerule=0pt,
  framesep=4pt,
  xleftmargin=4pt,
  xrightmargin=4pt,
  breaklines=true,
  breakatwhitespace=false,
  columns=fullflexible,
  keepspaces=true,
  upquote=true,
  literate={—}{{-}}1,
  escapeinside={(*@}{@*)},
}
\usetikzlibrary{arrows.meta,positioning,fit,backgrounds,calc}

\usetikzlibrary{shapes.geometric}

\newcommand{\figFontTask}{\scriptsize}           %
\newcommand{\figFontStepHeader}{\scriptsize\bfseries} %
\newcommand{\figFontBody}{\tiny}                 %
\newcommand{\figFontMeta}{\tiny\itshape}         %
\newcommand{\figFontMetaCode}{\tiny\upshape}     %
\newcommand{\figFontPanelCode}{\scriptsize\ttfamily}  %

\definecolor{caHeaderFill}{HTML}{F4D77A}
\definecolor{caBodyFill}{HTML}{FFFFFF}
\definecolor{caBorder}{HTML}{C8A04A}
\definecolor{faHeaderFill}{HTML}{B8D2EE}
\definecolor{faBodyFill}{HTML}{FFFFFF}
\definecolor{faBorder}{HTML}{6C8CB4}
\definecolor{stepDesc}{HTML}{1F4E79}            %
\definecolor{stepMeta}{HTML}{7A7A7A}            %
\definecolor{codeBg}{HTML}{F1F1F1}
\definecolor{codeFg}{HTML}{2A2A2A}
\definecolor{codeBorder}{HTML}{D0D0D0}
\definecolor{odHoleFill}{HTML}{F7CFCF}          %
\definecolor{odHoleText}{HTML}{9C2B2B}          %
\definecolor{odObsFill}{HTML}{CFDFF7}           %
\definecolor{taskBorder}{HTML}{555555}          %
\definecolor{paneDivider}{HTML}{888888}         %

\newcommand{\figStepInnerSep}{4pt}              %
\newcommand{\figHeaderStripHeight}{0.34cm}      %
\newcommand{\figRound}{0pt}                     %
\newcommand{\figLineW}{0.4pt}                   %

\tikzset{
  fig step base/.style={
    rectangle,
    rounded corners=\figRound,
    line width=\figLineW,
    inner sep=\figStepInnerSep,
    align=left,
    font=\figFontBody,
    text=stepDesc,
  },
  fig ca step/.style={
    fig step base,
    draw=caBorder, fill=caBodyFill,
    path picture={
      \fill[caHeaderFill]
        (path picture bounding box.north west)
        rectangle ([yshift=-\figHeaderStripHeight]path picture bounding box.north east);
    },
  },
  fig fa step/.style={
    fig step base,
    draw=faBorder, fill=faBodyFill,
    path picture={
      \fill[faHeaderFill]
        (path picture bounding box.north west)
        rectangle ([yshift=-\figHeaderStripHeight]path picture bounding box.north east);
    },
  },
  fig task box/.style={
    rectangle, rounded corners=\figRound,
    draw=taskBorder, dashed, line width=0.4pt,
    inner sep=5pt, align=left,
    font=\figFontTask,
  },
}

\newcommand{\figFontTraj}{\fontsize{7}{8.2}\selectfont}             %
\newcommand{\figFontTrajCode}{\fontsize{5.9}{6.8}\selectfont\ttfamily} %
\newcommand{\figFontChip}{\fontsize{5.6}{6.2}\selectfont\bfseries}  %
\newcommand{\figFontLane}{\footnotesize\bfseries}                   %

\definecolor{chipGoalFill}{HTML}{2E7D4F}      %
\definecolor{chipGoalTint}{HTML}{E6F2EB}
\definecolor{chipRestFill}{HTML}{C0392B}      %
\definecolor{chipRestTint}{HTML}{FBE8E6}
\definecolor{chipSumFill}{HTML}{CC7A1F}       %
\definecolor{chipSumTint}{HTML}{FDF0E0}
\definecolor{codeHiFill}{HTML}{FFF2B8}        %

\tikzset{
  fig chip/.style={
    rectangle, rounded corners=1.5pt, inner xsep=2.2pt, inner ysep=1.1pt,
    font=\figFontChip, text=white,
  },
  fig chip out/.style={
    rectangle, rounded corners=1.5pt, inner xsep=2.2pt, inner ysep=0.8pt,
    line width=0.4pt, font=\figFontChip,
  },
}

\newcommand{\figChip}[2]{\tikz[baseline=(c.base)]{\node[fig chip, fill=#1] (c) {#2};}}
\newcommand{\figChipOut}[2]{\tikz[baseline=(c.base)]{\node[fig chip out, draw=#1, text=#1] (c) {#2};}}
\newcommand{\figBlock}[2]{%
  \par\vspace{1.3pt}\noindent
  \colorbox{#1}{\parbox{\dimexpr\linewidth-5pt\relax}{\figFontTraj #2}}%
  \par\vspace{0.3pt}}
\makeatletter
\newcommand{\figDrop}[1]{{\ifx\f@family\ttdefault\figFontMetaCode\else\figFontMeta\fi
  \color{stepMeta}\dots(#1)\dots}}
\makeatother
\newcommand{\figCodeLine}[1]{%
  \par\vspace{1.3pt}\noindent
  \colorbox{codeBg}{\parbox{\dimexpr\linewidth-5pt\relax}{\figFontTrajCode\color{codeFg}#1}}%
  \par\vspace{0.3pt}}
\newcommand{\figHi}[1]{{\setlength{\fboxsep}{0.6pt}\colorbox{codeHiFill}{#1}}}

\newcommand{\systemnamename}[0]{ODFuse} %

\newcommand{\systemname}[0]{\textsf{\systemnamename{}}}
\newcommand{\baselinename}[0]{vanilla CodeAct} %
\newcommand{\Baselinename}[0]{Vanilla CodeAct} %

\newif\ifrevmarks \revmarkstrue
\definecolor{revblue}{rgb}{0.0,0.2,0.75}
\newcommand{\revcolor}{\ifrevmarks\color{revblue}\fi}
\DeclareRobustCommand{\rev}[1]{{\revcolor#1}}

\newif\ifpreprint \preprinttrue
\ifpreprint \revmarksfalse \iclrfinalcopy \fi

\title{\systemnamename{}: Observation-Dependency-Guided Step Fusion for Efficient Tool-Use Agents}

\ifpreprint
\author{Hyunwoo Jung, Sieun Park, Minkyu Shim \& Youngki Lee \\
Seoul National University, Seoul, South Korea \\
\texttt{abc7210@snu.ac.kr}, \texttt{\{sieun.park,minkyu.shim\}@hcs.snu.ac.kr}, \texttt{youngkilee@snu.ac.kr}}
\else
\author{Anonymous authors \\ Paper under double-blind review}
\fi



\begin{document}

\maketitle
\ifpreprint\lhead{Preprint. Under review.}\fi
\suppressfloats[t]%

\begin{abstract}

A multi-step tool-use LLM agent must end a step before any operation with an \emph{observation dependency}: it cannot determine how it uses an intermediate result until it observes that result.
Existing agents such as \baselinename{} satisfy this dependency only implicitly: they stop after every short block of code and pay for a new round of model reasoning at every stop.
Fusing regardless removes those stops, but the agent then acts on evidence it has not seen.
We introduce \systemname{}, a prompt-only extension of CodeAct agents that constructs each execution step according to observation dependency: it fuses observation-resolved operations and defers unresolved ones until their required evidence has been observed.
On two popular tool-use benchmarks (AppWorld and MCP-Universe) with four backbones, \systemname{} takes $27$--$78\%$ fewer steps than \baselinename{}, which cuts per-task cost by up to $50\%$ in most settings at a limited loss of accuracy.
It also commits \rev{$86\%$} fewer over-fusions \rev{on average} than an agent that fuses regardless, on the benchmark where that agent errs most.

\end{abstract}

\section{Introduction} \label{sec:introduction}

Multi-step tool-use agents~\citep{schick2023toolformer,li2023apibank,qin2024toolllm,zhou2024webarena} operate in everyday applications (scheduling, emails, payments) under \emph{partial observability}: the agent sees application state only through what its own calls return.
It alternates between acting and observing~\citep{yao2023react}, and where each step ends is its own choice.
A step can run several \emph{operations}, each a tool call or a computation on a call's result, such as parsing or filtering.
An operation carries an \emph{observation dependency} when the agent must observe an intermediate result before it can determine how the operation uses that result.
Operations without this dependency may join the current step; the others must wait.
Asked to \emph{update RSVPs as per their latest replies} for a reunion party, the agent can fetch the replies but cannot write the update in the same step.
Only after the model has read a reply such as Tracy's `Okay, my plans got canceled, I'll be at the reunion!' can the next step mark her as coming (Figure~\ref{fig:obs_dep_forms}c).

\begin{figure}[!t]
\centering

\providecommand{\odpre}[1]{{\setlength{\fboxsep}{0.7pt}%
  \colorbox{odHoleFill}{\strut\textcolor{odHoleText}{#1}}}}
\providecommand{\odobs}[1]{{\setlength{\fboxsep}{0.7pt}%
  \colorbox{odObsFill}{\strut#1}}}
\providecommand{\q}{\textquotesingle}
\providecommand{\odskip}[1]{{\color{stepMeta}\sout{#1}}}
\providecommand{\odcode}[1]{{\setlength{\fboxsep}{1.5pt}%
  \colorbox{codeBg}{\parbox[t]{\dimexpr\linewidth-3pt\relax}{%
    \figFontPanelCode\color{codeFg}#1}}}}
\providecommand{\odghost}[1]{{\setlength{\fboxsep}{1.5pt}\setlength{\fboxrule}{0.4pt}%
  \fcolorbox{codeBorder}{white}{\parbox[t]{\dimexpr\linewidth-3pt-2\fboxrule\relax}{%
    \figFontPanelCode\color{stepMeta}\sout{#1}}}}\par\vspace{3pt}}
\providecommand{\odform}[2]{%
  \rightskip=0pt plus 1fil\relax\hyphenpenalty=10000\relax
  {\figFontTask\color{stepDesc}(#1)~\textbf{#2}}}
\providecommand{\odread}[2]{%
  \par\vspace{1pt}\rightskip=0pt plus 1fil\relax
  {\figFontTask\color{stepDesc}\odobs{not observed}~#1}\hspace{4pt}%
  {\figFontTask\color{odHoleText}$\to$ #2}}
\providecommand{\odseen}[1]{%
  \par\vspace{1pt}\rightskip=0pt plus 1fil\relax
  {\figFontTask\color{stepDesc}\odobs{observed}~{\figFontPanelCode #1}}%
  \par\vspace{1pt}}

\setlength{\tabcolsep}{3pt}
\begin{tabular}{@{}p{0.128\textwidth}p{0.42\textwidth}p{0.42\textwidth}@{}}
\toprule
\multicolumn{3}{@{}p{\textwidth}@{}}{%
  {\figFontTask\color{stepDesc}%
   \odpre{Pink} is what a step wrote without observing; \odskip{grey} is the
   observing step it skipped; \odobs{blue} is what \systemname{} observed
   before writing the next step.}}\\[1pt]
\midrule
 & {\figFontTask\color{stepDesc}\textbf{Fuses across the observation dependency}~(AggFuse)}
 & {\figFontTask\color{stepDesc}\textbf{Stops at the observation dependency}~(\systemname{})} \\
\midrule

\odform{a}{Tool choice} &
  \odghost{api\_docs.show\_api\_descriptions(\q{}simple\_note\q{})}%
  \odcode{notes = simple\_note.\odpre{show\_notes}(...)}
  \odread{the API list}%
         {\texttt{No API named \q{}show\_notes\q{} found in the simple\_note app.}} &
  \odcode{api\_docs.show\_api\_descriptions(\q{}simple\_note\q{})}
  \odseen{[..., search\_notes, show\_note, ...]}
  \odcode{notes = simple\_note.search\_notes(query=...)} \\[3pt]

\odform{b}{Parsing} &
  \odcode{note = simple\_note.show\_note(...)[\q{}content\q{}]\\
    for b in note.split(\q{}\textbackslash{}n\textbackslash{}n\q{}):\\
    \hspace*{2em}name = \odpre{b.split(\q{}\textbackslash{}n\q{})[0].split(\q{}: \q{})[1]}\\
    \hspace*{2em}\textcolor{stepMeta}{\# line 1 = a date, line 2 = \q{}a, b\q{}}}
  \odread{the note's layout}%
         {\texttt{IndexError: list index out of range}} &
  \odcode{note = simple\_note.show\_note(...)[\q{}content\q{}]}
  \odseen{\parbox[t]{\dimexpr\linewidth-4.2em\relax}{Meeting Name: Project Kickoff Meeting\\
          Attendees:\\
          - Denise\\
          - Matthew \ldots}}
  \odcode{for b in note.split(\q{}Meeting Name: \q{})[1:]:\\
    \hspace*{2em}name = b.split(\q{}\textbackslash{}n\q{})[0]\\
    \hspace*{2em}who = [l[2:] for l in b.split(\q{}\textbackslash{}n\q{})\\
    \hspace*{4em}if l.startswith(\q{}- \q{})]} \\[3pt]

\odform{c}{Semantic analysis} &
  \odcode{msgs = phone.search\_text\_messages(...)\\
    if re.search(\odpre{r"yes|coming"}, m):\\
    \hspace*{2em}rsvp[name] = \q{}yes\q{}}
  \odread{Tracy's reply, \texttt{Okay, my plans got cancelled. I\q{}ll be at
          the reunion!}}%
         {matches neither word, so her row stays \texttt{unknown}} &
  \odcode{msgs = phone.search\_text\_messages(...)}
  \odseen{Tracy: "Okay, my plans got cancelled. I\q{}ll be at the reunion!"}
  \odcode{rsvp[\q{}Tracy\q{}] = \q{}yes\q{}~~~\textcolor{stepMeta}{\# no pattern needed}} \\
\bottomrule
\end{tabular}

\caption{Representative examples of observation dependency on AppWorld's tools: a step
that fuses across the dependency (left; AggFuse, Section~\ref{sec:challenges})
and \systemname{}'s steps, which stop at it and observe (right). Pink marks
code the fused step wrote without observing, grey strikethrough marks the
observing step it skipped, and blue marks what \systemname{} observed. Where each
step stops and what it observes come from the runs; the code is shortened, and the
code after each stop in (b) and (c), like the error in (b), is illustrative.}
\label{fig:obs_dep_forms}
\end{figure}

Existing agents satisfy this dependency only implicitly, at the price of more steps and higher cost.
They keep each step to a small chunk of operations, and so stop far more often than the dependency requires.
Each stop costs a new round of reasoning tokens.
When the next operation does not need to observe the previous result, those tokens are wasted.
Fusing regardless removes the stops the dependency requires: the agent then acts on evidence it has not seen, and a wrong guess either raises an error or silently leaves the task in the wrong state.
Section~\ref{sec:challenges} measures both costs.

We introduce \systemname{}, a step-construction rule for CodeAct agents~\citep{wang2024executable} that fuses as many operations into one step as observation dependency allows, and so cuts per-task cost sharply while keeping accuracy close to \baselinename{}'s; it is given to the model as a prompt instruction and needs no additional component.
To realize this rule, we develop \emph{eager-ready fusion}: each step takes every operation that is ready, meaning the observations it needs are already in hand, including the lookups that deferred operations wait on, so the evidence those operations need is observed by the next step.

We evaluate \systemname{} on two tool-use agent benchmarks (AppWorld and MCP-Universe) with four reasoning-augmented LLM backbones (Gemini-2.5-Pro, GPT-5, Gemma-4-31B, and Qwen3.6-27B).
Compared with \baselinename{}, \systemname{} takes $27$--$78\%$ fewer steps, which cuts per-task cost by up to $50\%$ in most settings at a limited loss of accuracy.
It also commits \rev{$86\%$} fewer over-fusions \rev{on average} than an agent instructed to fuse as far as it can, on the benchmark where that agent errs most.
A fusion detector, run on the emitted code, confirms that the criterion is what governs where its steps end.

\section{Related Work}
\label{sec:related_work}

\noindent \textbf{Fusing operations by data dependency.}
Prior work fuses several tool operations into one step by \emph{data dependency}: a later operation consumes a value an earlier one returns, and a runtime variable can carry it without a further model decision.
CodeAct exploits this within a block, since with executable code as the action space a value one call returns reaches the next as a variable~\citep{wang2024executable}; later work treats code as a concise, verifiable medium for tool invocation~\citep{lu2025codetool}.
Planners make the same dependency explicit across a task.
Graph planners run each round's independent calls in parallel and write a dependent call only after observing its inputs~\citep{zhu2025divide,wu2025gap}.
Compiler-style planners batch calls before execution~\citep{kim2024llmcompiler,singh2024llmtoolcompiler}, and ReWOO and Chain-of-Abstraction fix the plan or the reasoning chain first and substitute observations into it afterward~\citep{xu2023rewoo,gao2025chain}.
LLMCompiler also replans, ending a plan once its planner can plan no further without executing it.
These methods account for observation dependency implicitly by waiting for results when a round or plan ends.
\systemname{} makes it the explicit criterion for where a step ends: it adds a dependent operation to the step once the history fixes how the operation uses the result, and stops before one that must first observe it (Section~\ref{sec:fusion_opportunity} shows this criterion governs both cost and correctness).

\vspace{3pt}
\noindent \textbf{Complementary efficiency levers.}
Gating methods weigh the model's own knowledge against external calls to decide when invocation is warranted~\citep{qian2025smart,xu2025alignment}, work on tool retrieval and representation examines which tool is selected or exposed~\citep{su2025toolscaler,xu2024iterfeedback,shi2025toolret}, and further methods train for tool-use generalization or personalization~\citep{he2025gentool,xu2025petoolllm} or refine agent prompts and tool descriptions~\citep{wu2025joint,yuan2025easytool}.
A further family shrinks what each call consumes or produces: compressing input prompts~\citep{jiang2023llmlingua,jiang2024longllmlingua}, pruning or compressing agent history~\citep{xiao2025agentdiet,kang2025acon}, or shortening per-call reasoning~\citep{han2025token,qiao2025concise,xu2025chainofdraft}.
They decide whether a call is made, which tool it uses, or how many tokens it consumes and produces; \systemname{} decides how many observation-resolved operations run inside one step, and is complementary to all of them.

\section{Observation Dependency Governs Both Cost and Correctness}
\label{sec:fusion_opportunity}

\label{subsec:obs_dep}

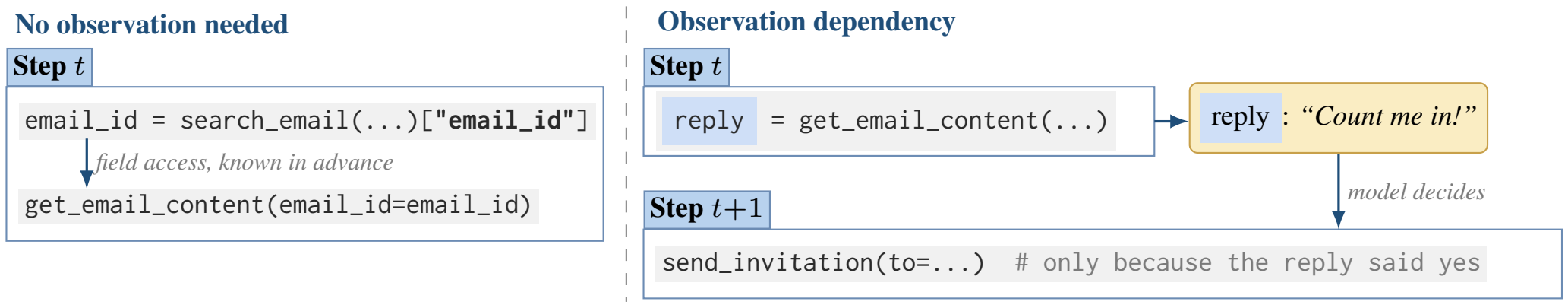
\begin{figure}[!h]
\centering
\begin{tikzpicture}[
  font=\figFontTask,
  step/.style={draw=faBorder, line width=\figLineW, fill=faBodyFill,
               inner sep=3pt, anchor=north west, align=left},
  hdr/.style={fill=faHeaderFill, draw=faBorder, line width=\figLineW,
              inner sep=1.5pt, anchor=south west, font=\figFontStepHeader},
  op/.style={fill=codeBg, inner sep=1.5pt, font=\figFontPanelCode,
             text=codeFg, anchor=west},
  lbl/.style={font=\figFontTask, text=stepDesc},
  meta/.style={font=\figFontMeta, text=stepMeta},
  flow/.style={-latex, line width=0.6pt},
]

\node[lbl, anchor=west] at (0,1.17) {\textbf{No observation needed}};
\draw[faBorder, line width=\figLineW] (0.05,0.62) rectangle (5.25,-0.72);
\node[hdr] at (0.05,0.62) {Step $t$};
\node[op] (a1) at (0.15,0.32)  {email\_id = search\_email(...)[\textbf{"email\_id"}]};
\node[op] (a2) at (0.15,-0.42) {get\_email\_content(email\_id=email\_id)};
\draw[flow, stepDesc] (0.75,0.17) -- (0.75,-0.27)
  node[midway, right, meta, inner sep=2pt] {field access, known in advance};

\draw[paneDivider, dashed] (5.45,1.32) -- (5.45,-1.25);

\node[lbl, anchor=west] at (5.6,1.17) {\textbf{Observation dependency}};
\draw[faBorder, line width=\figLineW] (5.6,0.62) rectangle (10.05,0.02);
\node[hdr] at (5.6,0.62) {Step $t$};
\node[op] at (5.7,0.32) {\colorbox{odObsFill}{reply} = get\_email\_content(...)};
\node[draw=caBorder, fill=caHeaderFill!45, rounded corners=2pt, inner sep=2.5pt,
      align=left, anchor=north west, font=\figFontTask] (m) at (10.35,0.66)
  {\colorbox{odObsFill}{reply}: \itshape ``Count me in!''};
\draw[flow, stepDesc] (10.05,0.32) -- (m.west |- 0,0.32);
\draw[faBorder, line width=\figLineW] (5.6,-0.62) rectangle (13.6,-1.22);
\node[hdr] at (5.6,-0.62) {Step $t{+}1$};
\node[op] at (5.7,-0.92) {send\_invitation(to=...)~~\textcolor{stepMeta}{\# only because the reply said yes}};
\draw[flow, stepDesc] (m.south) -- (m.south |- 0,-0.62)
  node[midway, right, meta, inner sep=2pt] {model decides};
\end{tikzpicture}
\caption{The two forms of a dependency. \emph{Left}: no observation is needed; the
input is a field of the result, so both operations share one step.
\emph{Right}: observation dependency; whether to invite depends on
what the reply says.}
\label{fig:data_vs_obs_dep}
\end{figure}

An operation has an \emph{observation dependency} on an earlier one when how it uses the earlier result cannot be determined from the current instruction and the execution history, so the model must read the result before it can decide what to write (Figure~\ref{fig:data_vs_obs_dep}, right).
Figure~\ref{fig:obs_dep_forms} gives representative examples, in which the model must first observe which call exists, how a free-form result is laid out, or what a message means.
Every other dependency can be resolved without an observation: either the later operation needs only the state the earlier one leaves behind, such as logging in before using an app or creating a folder before a file inside it, or code written in advance decides how the later operation uses the earlier result (reading a field the response schema names, selecting by a criterion the task states, parsing a known format, or branching on a condition the task gives).
Either way, statement order carries the state and runtime variables carry the results, so both operations can share one step (left).

\label{sec:challenges}

When an agent fuses two operations that an observation dependency separates, it writes the later one without the observation it needs, which can lead to incorrect behavior. We call this an \emph{over-fusion}.
In Figure~\ref{fig:obs_dep_forms}, the fused steps in the left column presume which call exists, how a free-form result is laid out, or what a message means; the right column shows the same operations written after the observation.
To see what over-fusion costs, we run an aggressive-fusion probe (AggFuse): the same \baselinename{} agent simply instructed to pack as many operations as possible into each step.
We count its over-fusions with a \emph{fusion detector} that extracts candidate over-fusions from the emitted code.
Static analysis settles the candidates its rules cover, and an LLM judge settles the rest (Appendix~\ref{app:odv}).
AggFuse over-fuses often and is also less accurate (Table~\ref{tab:odv}): across the six task sets it commits up to $10.7$ over-fusions per task and loses between $3.2$ and $60.2$ percentage points (pp) of accuracy.

\begin{table}[t]
\small
\centering
\setlength{\tabcolsep}{6pt}
\begin{tabular}{l @{\hspace{14pt}} rr @{\hspace{18pt}} rr @{\hspace{18pt}} rr @{\hspace{18pt}} rr}
\toprule
 & \multicolumn{2}{c}{Under-fusion} & \multicolumn{2}{c}{Over-fusion} & \multicolumn{2}{c}{Score} & \multicolumn{2}{c}{Cost (m\$)} \\
\cmidrule(lr){2-3}\cmidrule(lr){4-5}\cmidrule(lr){6-7}\cmidrule(lr){8-9}
Task set & CA & AF & CA & AF & CA & AF & CA & AF \\
\midrule
AW \textsc{normal}    & 8.23 & 0.64 & 0.04 & 5.78 & 79.8 & 19.6 & 103.5 & 121.8 \\
AW \textsc{challenge} & 11.38 & 0.99 & 0.16 & 10.67 & 52.0 & 10.8 & 126.0 & 169.0 \\
\textsc{Financial}    & 0.53 & 0.07 & 0.00 & 0.80 & 72.7 & 55.2 &  58.0 &  72.1 \\
\textsc{Location}     & 5.83 & 0.49 & 0.03 & 1.74 & 81.7 & 75.7 &  97.9 &  74.9 \\
\textsc{Repository}   & 9.18 & 0.32 & 0.00 & 1.14 & 65.1 & 61.9 & 123.4 &  87.6 \\
\textsc{3D Design}    & 6.89 & 0.16 & 0.00 & 1.53 & 68.4 & 55.3 &  74.6 &  76.8 \\%
 
\bottomrule
\end{tabular}
\caption{Under-fusions and over-fusions per task, beside the score and cost of the same runs, for \baselinename{} (CA) and AggFuse (AF) under Gemini-2.5-Pro on two AppWorld (AW) splits and four MCP-Universe domains (Section~\ref{sec:setup}, which also defines Score and Cost; m\$ is milli-USD per task).}
\label{tab:odv}
\end{table}

\label{subsec:reasoning_cost_bottleneck}

\begin{figure}[t]
\centering
\begin{tikzpicture}[x=1cm, y=1cm]

\providecommand{\odgap}[1]{%
  {\figFontMeta\color{stepMeta}$\triangleright$~observation dependency: none (#1)}}

\node[fig task box, text width=13.10cm, inner sep=3pt, anchor=north west,
      font=\figFontTraj] (task) at (0,0) {%
  \textit{\textbf{Task:}}~Paul asked me for my song recommendations over
  email.~{\figFontMeta\color{stepMeta}\dots}~Please update the email draft with all of my
  liked songs that are in my song or album library or any of my
  playlists.~{\figFontMeta\color{stepMeta}\dots}~Once done, send the email.%
};

\node[anchor=north west, font=\figFontLane, text=stepDesc, inner sep=1pt]
  (hca) at ([yshift=-2pt]task.south west) {\Baselinename{}};
\node[anchor=base west, font=\figFontMeta, text=stepMeta, inner sep=1pt]
  at ([xshift=2pt]hca.base east) {$\cdot$~steps 8--10 of 22, one operation each};
\node[anchor=north west, font=\figFontLane, text=stepDesc, inner sep=1pt]
  (hfa) at (7.95, |- hca.north) {\systemname{} (Ours)};
\node[anchor=base west, font=\figFontMeta, text=stepMeta, inner sep=1pt]
  at ([xshift=2pt]hfa.base east) {$\cdot$~step 6 of 7, all four in one step};

\node[fig ca step, text width=7.55cm, inner sep=3pt, anchor=north west,
      font=\figFontTraj] (s8) at ([yshift=-2pt]hca.south west) {%
  {\figFontStepHeader Step~8}%
  \figBlock{chipRestTint}{%
    \figChip{chipRestFill}{Restated goal}~%
    The user wants to update a draft email to Paul with all of their
    ``liked songs'' that are in their song library, album library, or any of
    their playlists.}%
  \figBlock{chipRestTint}{%
    \figChip{chipRestFill}{Restated plan}~%
    Plan: 1. Get all liked songs using
    \texttt{show\_liked\_songs}.~\figDrop{5 more steps, then 9 lines
    re-deriving what the instruction asks for}}%
  \figCodeLine{page = ...\figHi{show\_liked\_songs}(access\_token=spotify\_login['access\_token'],\\
    ~~page\_index=i)~\figDrop{5 more lines accumulating the pages}}%
};

\node[anchor=north west, inner sep=1pt] (g8) at ([yshift=-1pt]s8.south west)
  {\odgap{the song-library fetch needs only the access token}};
\node[fig ca step, text width=7.55cm, inner sep=3pt, anchor=north west,
      font=\figFontTraj] (s9) at ([yshift=-1pt]g8.south west) {%
  {\figFontStepHeader Step~9}~\figChipOut{chipRestFill}{Restated goal}%
  \figBlock{chipSumTint}{%
    \figChip{chipSumFill}{Summarized previous results}~%
    I have already: 1. Logged into Gmail and found the draft (draft\_id: 518).
    2. Logged into Spotify. 3. Retrieved all liked songs.}%
  \figBlock{chipRestTint}{%
    \figChip{chipRestFill}{Restated plan}~%
    Now I need to: 1. Get the song library.~\figDrop{5 more items, then
    4 lines restating the set expression}}%
  \figCodeLine{page = ...\figHi{show\_song\_library}(access\_token=spotify\_login['access\_token'],\\
    ~~page\_index=i)~\figDrop{5 more lines accumulating the pages}}%
};

\node[anchor=north west, inner sep=1pt] (g9) at ([yshift=-1pt]s9.south west)
  {\odgap{the album-library fetch needs neither list}};
\node[fig ca step, text width=7.55cm, inner sep=3pt, anchor=north west,
      font=\figFontTraj] (s10) at ([yshift=-1pt]g9.south west) {%
  {\figFontStepHeader Step~10}~\figChipOut{chipRestFill}{Restated goal}~%
  \figChipOut{chipRestFill}{Restated plan}%
  \figBlock{chipSumTint}{%
    \figChip{chipSumFill}{Summarized previous results}~%
    I have already:~\figDrop{the same two lines}~3. Retrieved liked songs
    (19 songs). 4. Retrieved song library (0 songs).}%
  \figCodeLine{page = ...\figHi{show\_album\_library}(access\_token=spotify\_login['access\_token'],\\
    ~~page\_index=i)~\figDrop{5 more lines accumulating the pages}}%
};

\node[fig fa step, text width=5.25cm, inner sep=3pt, anchor=north west,
      font=\figFontTraj] (fa) at (7.95, |- s8.north) {%
  {\figFontStepHeader Step~6}%
  \figBlock{chipRestTint}{%
    \figChip{chipRestFill}{Restated goal}~%
    I need to update this body with all liked songs that are in the song
    library, album library, or any playlists.}%
  \figBlock{chipRestTint}{%
    \figChip{chipRestFill}{Restated plan}~%
    Plan: 1. Retrieve all liked songs. 2. Retrieve all songs in the song
    library.~\figDrop{2 more}}%
  \figBlock{chipGoalTint}{%
    \figChip{chipGoalFill}{Fusion check}~%
    Phase 1 (a) Pre-requisite-met: \texttt{show\_liked\_songs},
    \texttt{show\_song\_library}, \texttt{show\_album\_library},
    \texttt{show\_playlist\_library}. (b) Pre-requisite fetches: none.}%
  \figCodeLine{liked\_songs~~~~~ = get\_all\_pages(\\
    ~~...\figHi{show\_liked\_songs}, access\_token=tok)\\
    song\_library~~~~ = get\_all\_pages(\\
    ~~...\figHi{show\_song\_library}, access\_token=tok)\\
    album\_library~~~ = get\_all\_pages(\\
    ~~...\figHi{show\_album\_library}, access\_token=tok)\\
    playlist\_library = get\_all\_pages(\\
    ~~...\figHi{show\_playlist\_library}, access\_token=tok)\\
    \figDrop{the 8-line paging helper}}%
};

\end{tikzpicture}
\caption{Reasoning repeated at under-fusions. In steps 8--10, \Baselinename{}
(left) fetches one list per step, and each step restates the goal and
the plan (steps 9 and 10 also re-summarize earlier results); \systemname{}
(right) fetches all four lists in one step and restates the goal and the plan
once.}
\label{fig:fusion_case}
\end{figure}
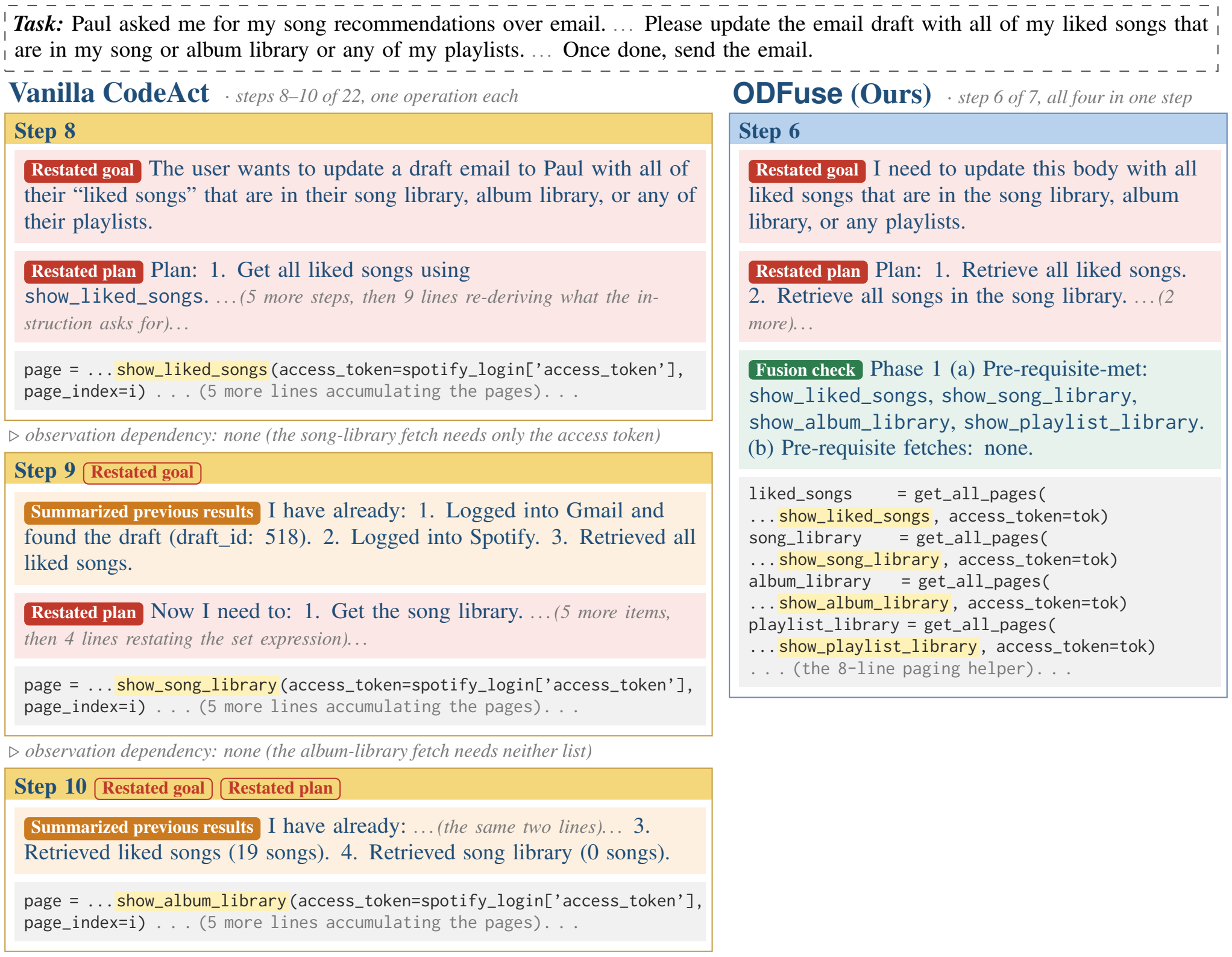

The naive way to avoid over-fusion, stopping after each short group of operations as \baselinename{} does, leads to high cost.
Each stop costs a fresh round of hidden deliberation that restates the goal and the plan and re-summarizes earlier results (Section~\ref{sec:evaluation}; Figure~\ref{fig:fusion_case}).
When the next step uses nothing from the observation a stop paid for, we call that stop an \emph{under-fusion}.
We count them at the stops between two tool-calling steps and, on AppWorld, at the stops next to a documentation lookup, leaving out stops after a failed step; a stop is under-fused when nothing the next step does with the previous step's output needs that output to have been observed (Appendix~\ref{app:odv}).
By this count, most such stops in a \baselinename{} trajectory are under-fused on both benchmarks (Table~\ref{tab:odv}; Appendix~\ref{app:odv}).

\section{\systemname{}}
\label{sec:operation_fusion}
\label{subsec:dep_check}

\systemname{} is a CodeAct agent that instructs the model to fuse operations into one step as far as observation dependency allows, so that a task takes fewer steps while the agent still acts on evidence it has observed.
It realizes this by \emph{eager-ready fusion}: every ready operation, meaning the observations it needs are in hand, enters the current block, including the lookup each deferred operation is waiting on whenever that lookup is itself ready.
The right column of Figure~\ref{fig:obs_dep_forms} shows where \systemname{}'s steps end on real AppWorld tasks.

\begin{figure}[t]
\centering
\includegraphics[width=\textwidth]{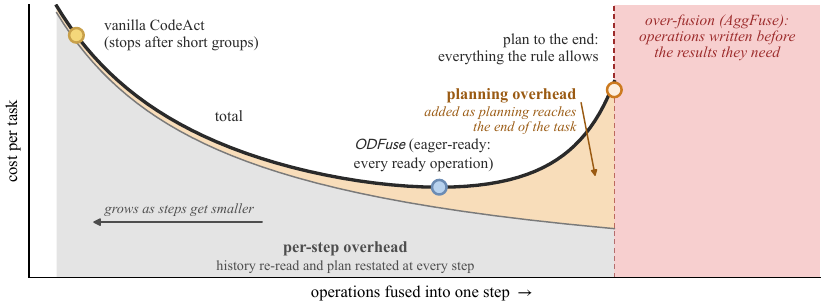}
\caption{\rev{Why \systemname{} stops at eager-ready fusion (schematic: the areas illustrate the trade-off and are not measured). The per-step overhead (grey) is paid again at every step, so it grows as steps get smaller. The planning overhead (orange), stacked on top, grows steeply as fusion approaches everything the observation-dependency rule allows. Their sum (black) is lowest near eager-ready fusion. Fusing past the rule, as AggFuse does, writes operations before the results they need (red).}}
\label{fig:fusion_cost}
\end{figure}

\rev{Eager-ready fusion judges readiness only for the operations the agent is about to write, to strike a balance between the \emph{per-step overhead} and the \emph{planning overhead} (Figure~\ref{fig:fusion_cost}).
The per-step overhead is the history the model re-reads and the goal and plan it restates at every step, so it grows as steps get smaller.
The planning overhead is the reasoning spent deciding which operations may join a step, and it grows steeply as the agent plans the rest of the task to find every operation the observation-dependency rule allows.
Planning that far ahead of what the agent has observed is a form of overthinking~\citep{cuadron2025overthinking}, where a model favors extended internal reasoning over interacting with its environment.
An agent asked to plan that far also writes operations before the results they need (Appendix~\ref{app:plan_to_end}).}

\begin{figure}[t]
\begin{lstlisting}[style=promptstyle,breakatwhitespace=true]
[(*@\systemname{}@*) - Observation Dependency Instruction (condensed)]

Plan each step's code block in two phases. The step bundles exactly what Phase 1 selects - neither smaller (which skips fusible operations) nor larger (which includes operations Phase 1 rejects).

* Phase 1 (select operations). Include (a) every operation whose observation dependency is already satisfied, and (b) for every operation deferred to a later step, a fetch of the observation it is missing, if that fetch can be written from observations already in hand so that the next step can run it.

* Phase 2 (observation policy). For each selected operation, print what the next step needs to read; a value used only as an argument passes on as a variable without printing.
\end{lstlisting}
\caption{\systemname{}'s instruction, condensed to the parts that construct a step: which operations enter the block, including a fetch for each deferred one (Phase~1), and which results it prints for the next step (Phase~2). The full prompt is in our released code.\protect\footnotemark}
\label{fig:odfuse_rule}
\end{figure}
\footnotetext{\url{https://anonymous.4open.science/r/odfuse-anon-B865/}}

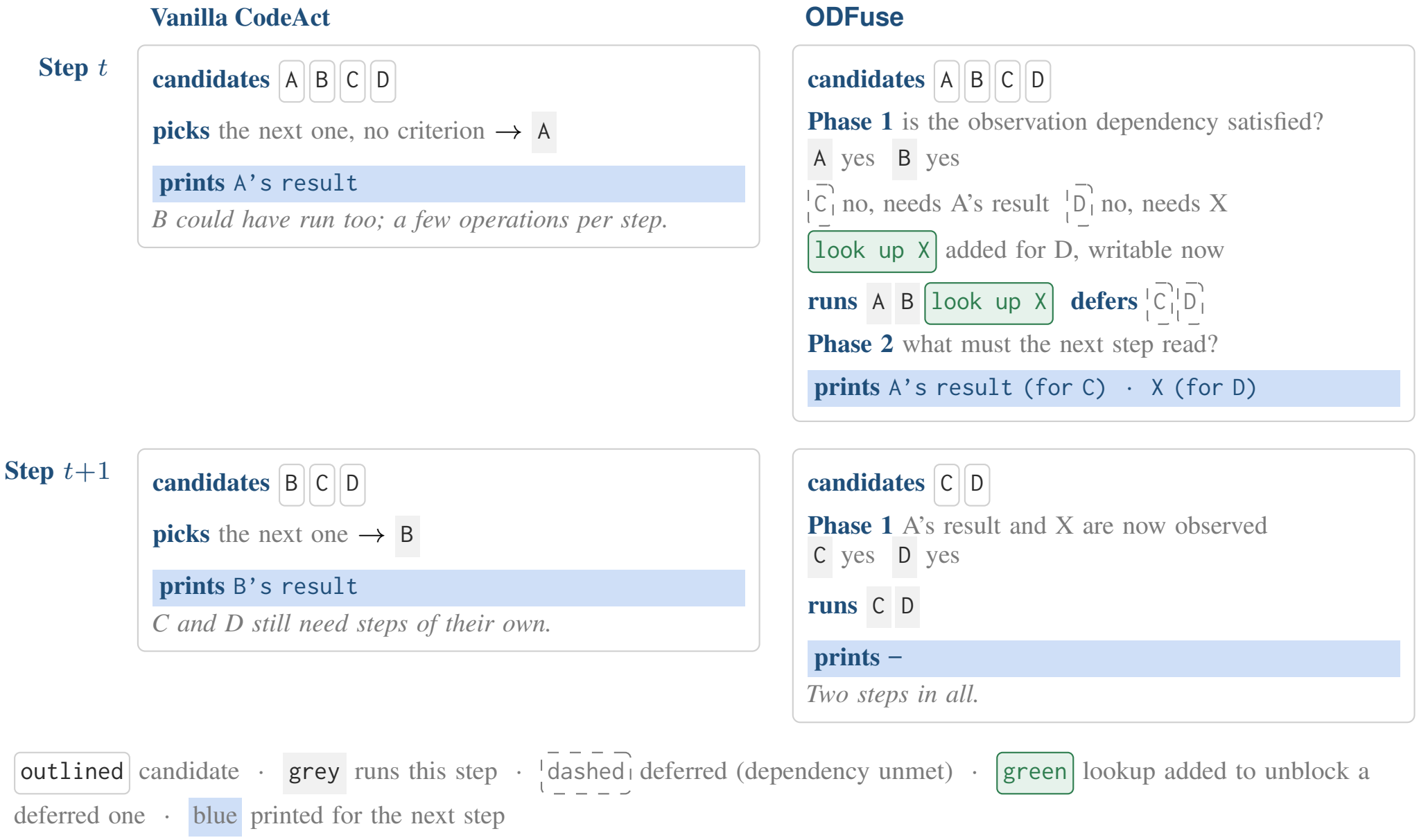
\begin{figure}[t]
\centering
\providecommand{\tpCand}[1]{\tikz[baseline=(c.base)]{\node[draw=codeBorder, line width=0.4pt, rounded corners=1.5pt, inner sep=1.6pt, minimum size=0pt, text width=, font=\figFontPanelCode, text=codeFg] (c) {\strut#1};}}
\providecommand{\tpRun}[1]{{\setlength{\fboxsep}{1.6pt}\colorbox{codeBg}{\strut\figFontPanelCode\color{codeFg}#1}}}
\providecommand{\tpWait}[1]{\tikz[baseline=(c.base)]{\node[draw=stepMeta, dashed, line width=0.4pt, rounded corners=1.5pt, inner sep=1.6pt, minimum size=0pt, text width=, font=\figFontPanelCode, text=stepMeta] (c) {\strut#1};}}
\providecommand{\tpAdd}[1]{\tikz[baseline=(c.base)]{\node[draw=chipGoalFill, fill=chipGoalTint, line width=0.4pt, rounded corners=1.5pt, inner sep=1.6pt, minimum size=0pt, text width=, font=\figFontPanelCode, text=chipGoalFill] (c) {\strut#1};}}
\providecommand{\tpLbl}[1]{{\figFontTask\bfseries\color{stepDesc}#1}}
\providecommand{\tpGrey}[1]{{\figFontTask\color{stepMeta}#1}}
\providecommand{\tpObs}[1]{\par\vspace{2.5pt}\noindent{\setlength{\fboxsep}{1.8pt}\colorbox{odObsFill}{\parbox{\dimexpr\linewidth-3.6pt\relax}{\figFontTask\color{stepDesc}\textbf{prints}~{\figFontPanelCode #1}}}}}
\providecommand{\tpNote}[1]{\par\vspace{2pt}\noindent{\figFontTask\itshape\color{stepMeta}#1}}

\begin{tikzpicture}[
  cell/.style={draw=codeBorder, line width=0.4pt, rounded corners=2pt,
               inner sep=4pt, text width=5.65cm, align=left, anchor=north west,
               font=\figFontTask},
  hdr/.style={anchor=south west, font=\figFontStepHeader, text=stepDesc},
  steplbl/.style={anchor=north east, align=right, font=\figFontStepHeader,
                  text=stepDesc, text width=1.1cm},
]
\node[hdr] at (1.3,0.05) {\Baselinename{}};
\node[hdr] at (7.55,0.05) {\systemname{}};

\node[steplbl] at (1.15,0) {Step $t$};
\node[cell] (ca1) at (1.3,0)
  {\tpLbl{candidates}~\tpCand{A}\,\tpCand{B}\,\tpCand{C}\,\tpCand{D}\\[1.5pt]
   \tpLbl{picks}~\tpGrey{the next one, no criterion}~$\to$~\tpRun{A}
   \tpObs{A's result}
   \tpNote{B could have run too; a few operations per step.}};
\node[cell] (od1) at (7.55,0)
  {\tpLbl{candidates}~\tpCand{A}\,\tpCand{B}\,\tpCand{C}\,\tpCand{D}\\[1.5pt]
   \tpLbl{Phase 1}~\tpGrey{is the observation dependency satisfied?}\\
   \tpRun{A}~\tpGrey{yes}~~\tpRun{B}~\tpGrey{yes}\\
   \tpWait{C}~\tpGrey{no, needs A's result}~~\tpWait{D}~\tpGrey{no, needs X}\\
   \tpAdd{look up X}~\tpGrey{added for D, writable now}\\[1.5pt]
   \tpLbl{runs}~\tpRun{A}\,\tpRun{B}\,\tpAdd{look up X}~~\tpLbl{defers}~\tpWait{C}\,\tpWait{D}\\[1.5pt]
   \tpLbl{Phase 2}~\tpGrey{what must the next step read?}
   \tpObs{A's result (for C)~~$\cdot$~~X (for D)}};

\node[cell, below=0.25cm of od1.south west, anchor=north west] (od2)
  {\tpLbl{candidates}~\tpCand{C}\,\tpCand{D}\\[1.5pt]
   \tpLbl{Phase 1}~\tpGrey{A's result and X are now observed}\\
   \tpRun{C}~\tpGrey{yes}~~\tpRun{D}~\tpGrey{yes}\\[1.5pt]
   \tpLbl{runs}~\tpRun{C}\,\tpRun{D}
   \tpObs{---}
   \tpNote{Two steps in all.}};
\node[cell] (ca2) at (od2.north west -| ca1.north west)
  {\tpLbl{candidates}~\tpCand{B}\,\tpCand{C}\,\tpCand{D}\\[1.5pt]
   \tpLbl{picks}~\tpGrey{the next one}~$\to$~\tpRun{B}
   \tpObs{B's result}
   \tpNote{C and D still need steps of their own.}};
\node[steplbl, xshift=-0.15cm] at (ca2.north west) {Step $t{+}1$};

\node[anchor=north west, font=\figFontTask, text=stepMeta, text width=13.4cm, align=left, yshift=-0.15cm] at (0,0 |- od2.south west)
  {\tpCand{outlined} candidate~~$\cdot$~~\tpRun{grey} runs this step~~$\cdot$~~\tpWait{dashed} deferred (dependency unmet)~~$\cdot$~~\tpAdd{green} lookup added to unblock a deferred one~~$\cdot$~~{\setlength{\fboxsep}{1.2pt}\colorbox{odObsFill}{\strut blue}} printed for the next step};
\end{tikzpicture}
\caption{Step construction in \baselinename{} and \systemname{} on four schematic candidate operations; time runs downward. \systemname{} selects the operations to run and the results to print according to the two phases of Figure~\ref{fig:odfuse_rule}.}
\label{fig:two_phases}
\end{figure}

\vspace{-3pt}

The instruction builds each step's code block in two phases (Figure~\ref{fig:odfuse_rule}); Figure~\ref{fig:two_phases} shows how the two phases handle four schematic operations, with \baselinename{} alongside.
The first phase decides what enters the block: every operation whose observation dependency is already satisfied and, for each operation it defers, a fetch of the observation that operation is missing, provided the fetch can itself be written from observations already in hand.
Here it admits \texttt{A} and \texttt{B}, defers \texttt{C} and \texttt{D}, and adds a lookup of \texttt{X}, because \texttt{D} needs \texttt{X} and the lookup itself needs nothing unobserved; \texttt{C} needs only \texttt{A}'s result, which \texttt{A}'s run provides.
Without that lookup, \texttt{D} would reach the next step with its dependency still unmet, and the agent would have to defer it again or over-fuse it.
The second phase decides what the block prints: what the next step must read, here \texttt{A}'s result and \texttt{X}, while a value used only as an argument passes on as a variable.
Step $t{+}1$ then runs \texttt{C} and \texttt{D} together, and the four operations take two steps.
\Baselinename{} runs \texttt{A} alone at step $t$ and \texttt{B} at step $t{+}1$, so \texttt{C} and \texttt{D} still need steps of their own.

We implement the procedure as a prompt instruction inside a standard CodeAct loop~\citep{wang2024executable}: the model writes a single block, a stateful runtime executes it against the available apps, and whatever the block prints becomes its observation and is appended to the history for the next pass.
\systemname{} needs no additional model call, verifier, or planning module, so it applies unchanged to any CodeAct agent.

\section{Evaluation}
\label{sec:evaluation}

\subsection{Experimental Setup}
\label{sec:setup}

\noindent \textbf{Benchmarks.}
We evaluate \systemname{} on \textbf{AppWorld}~\citep{trivedi2024appworld} (\textsc{test\_normal}, 168 tasks; \textsc{test\_challenge}, 417 tasks) and \textbf{MCP-Universe}~\citep{mcpuniverse2025} (\textsc{Financial Analysis}, 40; \textsc{Location Navigation}, 35; \textsc{Repository Management}, 28; \textsc{3D Design}, 19).
In MCP-Universe, we restrict to domains where \baselinename{} on Gemini-2.5-Pro scores above $50\%$, excluding \textsc{Web Search} ($24\%$) and \textsc{Browser Automation} ($30\%$); below that, the baseline completes too few tasks for a cost--accuracy trade-off to be read off the domain at all.
For MCP-Universe, we complete the tool descriptions with the output schemas that the released wrappers omit, identically for all methods (Appendix~\ref{app:output_schema_aug}).
We refer to each AppWorld split and each MCP-Universe domain as a \emph{task set}, and to a (backbone, task set) pair as a \emph{configuration}.

\vspace{3pt}
\noindent \textbf{Backbone models.}
We use four reasoning-augmented backbones from three developers, spanning both access
regimes: the proprietary Gemini-2.5-Pro~\citep{gemini2025} and
GPT-5~\citep{openai2025gpt5systemcard}, and the open-weight
Gemma-4-31B~\citep{google2026gemma4} and Qwen3.6-27B~\citep{qwen2026qwen36}, both served locally.
Decoding is fixed per backbone and identical across the compared
methods; Appendix~\ref{app:backbone_config} gives the setting
for every backbone.

\vspace{3pt}
\noindent \textbf{Compared methods.}
We compare three prompt-only variants that bracket the fusion axis, all sharing the same backbone, decoding settings, and tool interfaces to isolate the effect of the fusion scaffolding.
\textbf{\Baselinename{}}~\citep{wang2024executable}, the most accurate on average of the training-free baselines in Table~\ref{tab:baseline_suite}, is the CodeAct loop under the benchmark's released prompt.
Its step policy is the instruction \emph{write small chunks of code and only one chunk of code in every step}, which restates the original CodeAct prompt's \emph{attempt fewer things at a time}; AggFuse and \systemname{} modify this system prompt.
\textbf{AggFuse} is a \baselinename{} variant whose prompt instructs the agent to look as far ahead as possible and fuse as many operations as it can into a single step (prompt in our released code).
\textbf{\systemname{} (ours)} applies selective fusion under the explicit observation-dependency check of Section~\ref{subsec:dep_check}.
Table~\ref{tab:baseline_suite} further compares against six training-free efficiency methods from prior work, on Gemma-4-31B.

\vspace{3pt}
\noindent \textbf{Evaluation metrics.}
For AppWorld, we use \emph{Task Goal Completion} (TGC)~\citep{trivedi2024appworld}: binary pass/fail based on state-based unit tests.
For MCP-Universe, we use \emph{Average Evaluator Score} (AE)~\citep{mcpuniverse2025}: fraction of evaluators passed per task (partial credit).
Cost is per-task spend, computed from token-type accounting under an ideal prompt cache that bills every repeated prefix at the cached-input rate (Table~\ref{tab:token_pricing}); since whether a provider serves a prefix from cache depends on server load and provider policy, we assume the theoretically attainable 100\% prefix hit rate.
Appendix~\ref{app:pricing_regimes} re-runs the same runs at the providers' actual charges and with the cache disabled; the trend is unchanged, with \systemname{}'s savings equal to or larger in most settings.

\begin{table}[t]
\small
\centering
\setlength{\tabcolsep}{4pt}
\begin{tabular}{lcccccccccccc}
\toprule
 & \multicolumn{4}{c}{\Baselinename{}} & \multicolumn{4}{c}{AggFuse} & \multicolumn{4}{c}{\systemname{}} \\
\cmidrule(lr){2-5}\cmidrule(lr){6-9}\cmidrule(lr){10-13}
 & \multicolumn{2}{c}{AppWorld} & \multicolumn{2}{c}{MCP-U} & \multicolumn{2}{c}{AppWorld} & \multicolumn{2}{c}{MCP-U} & \multicolumn{2}{c}{AppWorld} & \multicolumn{2}{c}{MCP-U} \\
\cmidrule(lr){2-3}\cmidrule(lr){4-5}\cmidrule(lr){6-7}\cmidrule(lr){8-9}\cmidrule(lr){10-11}\cmidrule(lr){12-13}
Backbone & TGC & m\$ & AE & m\$ & TGC & m\$ & AE & m\$ & TGC & m\$ & AE & m\$ \\
\midrule
Gemini-2.5-Pro & 65.9 & 114.7 & 72.0 & 88.5 & 15.2 & 145.4 & 62.0 & 77.9 & 64.7 & 93.8 & 70.6 & 79.7 \\
GPT-5          & 75.5 & 240.7 & 69.0 & 115.1 & 13.5 & 413.5 & 71.2 & 65.3 & 76.4 & 129.4 & 72.8 & 89.0 \\
Gemma-4-31B    & 73.1 & 11.3 & 74.6 & 8.9 & 37.9 & 7.6 & 66.7 & 2.8 & 76.7 & 9.8 & 75.5 & 5.8 \\
Qwen3.6-27B    & 61.8 & 52.9 & 70.4 & 41.3 & 24.8 & 72.7 & 61.4 & 29.7 & 79.9 & 42.8 & 70.4 & 37.0 \\%
 
\bottomrule
\end{tabular}
\caption{Task Goal Completion (TGC, \%) on AppWorld (mean of \textsc{test\_normal}/\textsc{test\_challenge}) and Average Evaluator Score (AE, \%) on MCP-Universe (MCP-U; macro-averaged over its four domains), with per-task cost (m\$) in milli-USD under ideal prompt-cache pricing.
Appendix~\ref{app:additional_results} gives the values for each of the 24 configurations.}
\label{tab:aggregate_results}
\end{table}

\subsection{Does \texorpdfstring{\systemname{}}{ODFuse} Reduce Steps and Cost?}
\label{sec:q_cost}

\begin{table}[t]
\small
\centering
\setlength{\tabcolsep}{2.5pt}
\resizebox{\textwidth}{!}{%
\begin{tabular}{@{}lcccccccccccc@{}}
\toprule
 & \multicolumn{2}{c}{AW \textsc{normal}} & \multicolumn{2}{c}{AW \textsc{challenge}} & \multicolumn{2}{c}{\textsc{Financial}} & \multicolumn{2}{c}{\textsc{Location}} & \multicolumn{2}{c}{\textsc{Repository}} & \multicolumn{2}{c}{\textsc{3D Design}} \\
\cmidrule(lr){2-3}\cmidrule(lr){4-5}\cmidrule(lr){6-7}\cmidrule(lr){8-9}\cmidrule(lr){10-11}\cmidrule(lr){12-13}
Method & TGC & m\$ & TGC & m\$ & AE & m\$ & AE & m\$ & AE & m\$ & AE & m\$ \\
\midrule
\Baselinename{}       & 83.3 & 8.91 & 62.8 & 13.70 & 79.9 & 4.02 & 87.4 & 6.46 & 67.8 & 19.86 & 63.2 & 5.42 \\
\systemname{} (ours)  & 84.5 & 8.18 & 68.8 & 11.39 & 79.9 & 2.89 & 85.3 & 6.10 & 63.2 & 10.02 & 73.7 & 4.25 \\
AggFuse (ablation)    & 47.0 & 5.69 & 28.8 & 9.47 & 72.7 & 1.37 & 83.5 & 1.64 & 50.0 & 5.39 & 60.5 & 2.97 \\
One-line rule (ablation)& 76.2 & 6.62 & 57.3 & 9.63 & 70.8 & 2.66 & 87.1 & 5.70 & 64.7 & 9.16 & 68.4 & 2.55 \\
\midrule
ReAct                 & 67.9 & 21.04 & 48.0 & 20.80 & 61.7 & 5.95 & 86.3 & 11.33 & 54.9 & 39.24 & 65.8 & 5.96 \\
ReWOO                 & 19.0 & 7.02 & 12.5 & 7.56 & 48.3 & 4.59 & 70.3 & 6.49 & 50.5 & 7.69 & 50.0 & 2.87 \\
LLMCompiler           & 68.5 & 18.73 & 54.0 & 18.72 & 70.0 & 13.45 & 82.9 & 20.71 & 51.0 & 34.91 & 68.4 & 3.78 \\
TALE-EP               & 79.2 & 9.29 & 54.4 & 13.01 & 55.7 & 5.63 & 78.9 & 20.79 & 55.3 & 35.71 & 68.4 & 3.84 \\
Chain-of-Draft        & 82.7 & 11.22 & 57.6 & 15.17 & 59.2 & 4.06 & 86.1 & 14.92 & 53.7 & 34.94 & 63.2 & 3.40 \\
ACON                  & 81.5 & 12.25 & 56.1 & 15.57 & 51.7 & 8.79 & 84.5 & 10.59 & 58.1 & 32.58 & 60.5 & 6.56 \\%
 
\bottomrule
\end{tabular}%
}
\caption{Efficiency baselines on Gemma-4-31B; metrics, pricing, and task sets as in Table~\ref{tab:aggregate_results}. AW = AppWorld. Methods: \baselinename{}~\citep{wang2024executable}, ReAct~\citep{yao2023react}, ReWOO~\citep{xu2023rewoo}, LLMCompiler~\citep{kim2024llmcompiler}, TALE-EP~\citep{han2025token}, Chain-of-Draft~\citep{xu2025chainofdraft}, ACON~\citep{kang2025acon}. The One-line rule (ablation) is \baselinename{} with its step policy replaced by a one-sentence statement of the criterion (Section~\ref{sec:oneline}).}
\label{tab:baseline_suite}
\end{table}

\systemname{} takes fewer steps than \baselinename{} in every one of the $24$ configurations, by $27$--$78\%$, and costs less per task in $22$ of them, by up to $50\%$ (Table~\ref{tab:per_config}); averaged over each benchmark's task sets, it is cheaper for every backbone on both benchmarks (Table~\ref{tab:aggregate_results}).
The two configurations where cost rises are both Qwen3.6-27B: on \textsc{Financial Analysis} ($+5.7\%$) the higher cost buys $+4.9$~pp accuracy, while on \textsc{3D Design} ($+27.5\%$) accuracy is unchanged.
No prior efficiency method matches the saving: under one protocol on Gemma-4-31B, \systemname{} is cheaper than every prior method in Table~\ref{tab:baseline_suite} except ReWOO on five of the six task sets, and on the sixth, \textsc{3D Design}, the three further methods that undercut it give up $5.3$ to $10.5$~AE for the saving.
ReWOO is cheaper only because it rarely finishes a task: it fixes its plan before observing a result, scores $19.0$ and $12.5$ TGC on the two AppWorld splits, and trails \baselinename{} by $13$ to $32$~AE on MCP-Universe (Appendix~\ref{app:rewoo}).

The steps \systemname{} saves differ by benchmark, but on both, many of them are fetches of what later calls need (Appendix~\ref{app:step_sources}).
On AppWorld they make up $73$--$81\%$ of the savings: documentation reads $32$--$47\%$, and logging in and lookups, which obtain the access token and the records that later calls use, another $30$--$42\%$.
A call has an observation dependency on its API's documentation, but the read itself needs only the list of APIs, so \systemname{} reads the documentation of several calls in one step, where \baselinename{} spends a step on each.
On MCP-Universe, which has neither documentation reads nor logins, lookups make up $28$--$46\%$ of the saving and writes most of the rest, with lookups dominating on \textsc{Location Navigation} and writes on \textsc{3D Design}.
In each of the $24$ configurations, \systemname{} logs in, looks up, and writes through about as many distinct APIs as \baselinename{}, so the saving comes from fitting the same calls into fewer steps.

\subsection{Does It Preserve Task Performance?}
\label{sec:q_accuracy}
\label{sec:odv}%

Accuracy drops no more than $5$~pp below \baselinename{} in every configuration, and improves in $12$ of the $24$, by up to $+24.2$~pp (Qwen3.6-27B on AppWorld \textsc{test\_challenge}; Table~\ref{tab:per_config}).
Nine repeated runs on Gemma-4-31B confirm this: accuracy falls significantly on only one of the six task sets, by $1.29$~pp (Section~\ref{sec:repetition}).
Fusing without the dependency check does not preserve accuracy: across the four backbones, AggFuse's AppWorld TGC collapses to $13.5$--$37.9$ against \systemname{}'s $64.7$--$79.9$, and on MCP-Universe its AE is $1.6$--$9.0$~pp lower (Table~\ref{tab:aggregate_results}).
We attribute much of this difference to where the steps end (Appendix~\ref{app:boundary_placement}).
The fusion detector of Section~\ref{sec:challenges} (Appendix~\ref{app:odv}) shows that \systemname{}, on Gemini-2.5-Pro and \textsc{test\_normal}, stops needlessly far less often than \baselinename{} ($2.06$ against $8.23$ under-fusions per task) and fuses too early more often but still rarely ($0.26$ against $0.04$ over-fusions).
Against AggFuse, which fuses without checking, it commits \rev{$86\%$} fewer over-fusions on AppWorld\rev{, averaged over the four backbones (Appendix~\ref{app:boundary_placement})}.
\systemname{} is also more accurate than each of the six efficiency methods in Table~\ref{tab:baseline_suite} on five of the six task sets. On \textsc{Location Navigation}, ReAct ($86.3$) and Chain-of-Draft ($86.1$) score up to one point higher than \systemname{} ($85.3$), but at $1.9\times$ and $2.4\times$ its cost ($11.33$ and $14.92$ against $6.10$~m\$).
More task-specific analysis is in Appendix~\ref{app:task_specific_analysis}.

\subsection{Are the Savings Explained by Fewer Reasoning Rounds?}
\label{sec:q_reasoning}

Most of the savings come from generating fewer rounds of hidden reasoning.
On the proprietary backbones, averaged over the six task sets, hidden reasoning is $5$--$17\%$ of \baselinename{}'s token volume but $52$--$76\%$ of its bill (Figure~\ref{fig:cost-reduction}), and the model reasons once per step, so every step removed is one round of reasoning not generated.
Across the twelve configurations of Figure~\ref{fig:cost-reduction}, \systemname{} cuts $32$--$78\%$ of the steps; reasoning tokens fall on ten of them, by as much as $55\%$, and within each backbone, apart from \textsc{3D Design} and the two configurations where reasoning rises, the task sets where reasoning falls more are the ones where cost falls more.
The cost saving is smaller than the step saving in every configuration (Figure~\ref{fig:step-cost}) because a fused step reasons over more of the task than any step it replaced.
The two configurations where reasoning rises instead, Gemini-2.5-Pro on \textsc{Financial Analysis} and \textsc{Repository Management}, are the two where reasoning takes the smallest share of the bill: input tokens are $38\%$ and $49\%$ of it, against at most $17\%$ on GPT-5, and there the saving comes from the history that each removed step no longer feeds back to the model.

The efficiency baselines support the same explanation (Table~\ref{tab:baseline_suite}).
Methods that shorten what the model writes per step (TALE-EP, Chain-of-Draft) or compress the history it re-reads (ACON) do not target the number of steps, so the model still reasons once per step: they take $13.5$--$19.4$ steps on AppWorld \textsc{test\_normal}, close to or above the $13.9$ of \baselinename{} and far from the $5.8$ of \systemname{}, and none of the three is cheaper than \systemname{} outside \textsc{3D Design}.
ReWOO removes the stops by planning every call before execution, but its plan is a fixed list of calls with no loop, so it fails on AppWorld tasks whose number of calls depends on what earlier calls return, such as paging through a listing until it runs out (Appendix~\ref{app:rewoo}).
LLMCompiler instead replans: its planner ends a plan once it can plan no further without executing it, which respects observation dependency only implicitly, since nothing tells the planner which calls must wait for a result, the question \systemname{} answers for each operation; each plan also costs a planning call and a joining call.
It takes $16.4$ steps on AppWorld \textsc{test\_normal}, more than \baselinename{}'s $13.9$ and \systemname{}'s $5.8$, and costs more and scores lower than \baselinename{} on five of the six task sets, spending $3.4\times$ what \systemname{} does on \textsc{Location Navigation} ($20.7$ against $6.1$~m\$).

\subsection{Run-to-Run Variation}
\label{sec:repetition}

Repeated nine times, the single-run findings hold: on all six task sets
\systemname{} takes $26$--$65\%$ fewer steps, a reduction significant on every
one, and costs $7.6$--$42.0\%$ less, while accuracy falls significantly on only
one, \textsc{Location}, by $1.29$~pp (Table~\ref{tab:repetition}). We repeat the comparison on Gemma-4-31B,
changing only the sampling seed, nine runs per method on each AppWorld split and
each MCP-Universe domain, and report beside each difference $\delta^\star$, the tightest cap on
accuracy loss the nine runs support: with $95\%$ confidence \systemname{} loses
less than $\delta^\star$. \textsc{test\_challenge} gains on both axes: $+7.99$~pp,
ahead in all nine seeds ($p=0.004$), for $15.3\%$ less cost. The mean accuracy is lower on three domains: \textsc{Location} by $1.29$~pp,
\textsc{Repository} by $1.46$~pp, and \textsc{Financial} by $2.04$~pp, with
$\delta^\star$ of $2.1$, $3.2$, and $4.4$~pp.

\begin{table}[t]
\small
\centering
\setlength{\tabcolsep}{6pt}
\begin{tabular}{l c rr r r r}
\toprule
Task set & runs & \Baselinename{} & \systemname{} & $\Delta$ (pp) & $p$ & $\delta^\star$ (pp) \\
\midrule
AW \textsc{normal}    &  9 & $82.8 \pm 1.3$ & $83.5 \pm 1.2$ & $+0.73$ & $0.703$ & $0.8$ \\
AW \textsc{challenge} &  9 & $61.2 \pm 0.9$ & $69.1 \pm 0.5$ & $+7.99$ & $0.004$ & $0.0$ \\
\textsc{Financial}    &  9 & $78.8 \pm 1.6$ & $76.7 \pm 3.6$ & $-2.04$ & $0.207$ & $4.4$ \\
\textsc{Location}     &  9 & $86.1 \pm 0.7$ & $84.8 \pm 0.8$ & $-1.29$ & $0.039$ & $2.1$ \\
\textsc{Repository}   &  9 & $67.6 \pm 1.0$ & $66.1 \pm 2.1$ & $-1.46$ & $0.250$ & $3.2$ \\
\textsc{3D Design}    &  9 & $58.2 \pm 3.4$ & $61.4 \pm 2.7$ & $+3.22$ & $0.125$ & $0.0$ \\%
 
\bottomrule
\end{tabular}
\caption{Repeated runs on Gemma-4-31B. Accuracy (TGC on AppWorld (AW), AE on MCP-Universe) is the mean over runs with its $95\%$ confidence interval; $p$ is the p-value from a paired Wilcoxon signed-rank test over seed-matched runs; $\delta^\star$ is the accuracy loss ruled out by a one-sided $95\%$ bootstrap lower bound on the mean of the nine per-seed differences.}
\label{tab:repetition}
\end{table}

\subsection{Robustness to Prompt Wording}
\label{sec:paraphrase}

Rewriting \systemname{}'s instruction three ways keeps its step saving and most of
its cost saving, and costs at most $5.3$~pp of accuracy in all but one of the eighteen
(task set, rewrite) configurations (Table~\ref{tab:paraphrase}). We wrote three variations of
\systemname{}'s fusion instruction in Figure~\ref{fig:odfuse_rule} and ran each on
Gemma-4-31B: OD$_1$ keeps the same sentences with different words, OD$_2$ phrases
the same rules as commands to the model, and OD$_3$ rewrites the instruction from
scratch. All eighteen configurations stay $20$ to $69\%$ below
\baselinename{} in steps, and the cost saving holds in sixteen of the eighteen.
The accuracy gain is robust on AppWorld too, where five of the six configurations beat
\baselinename{} and the sixth is $0.6$~pp below it, and on \textsc{test\_challenge} the
three rewrites finish within three tasks of one another ($293$--$296$ of $417$), above
both \systemname{}'s $287$ and \baselinename{}'s $262$. On MCP-Universe, four of the
twelve configurations beat \baselinename{} and one ties it; the other seven fall no more
than $5.3$~pp below it, except OD$_3$ on \textsc{Financial Analysis} at $12.5$~pp. On
\textsc{Location Navigation}, where the nine runs of Section~\ref{sec:repetition} already place
\systemname{} $1.29$~pp below \baselinename{}, the three rewrites sit $1.5$ to $1.8$~pp
below it, close to the original wording's $2.0$~pp. On \textsc{3D Design} they score
$5.3$ to $10.5$~pp below OD, whose single run of $73.7$ lies above its nine-run mean of
$61.4$ (Section~\ref{sec:repetition}).

\begin{table}[t]
\small
\centering
\setlength{\tabcolsep}{1.8pt}
\begin{tabular}{l @{\hspace{6pt}} rrrrr @{\hspace{8pt}} rrrrr @{\hspace{8pt}} rrrrr}
\toprule
 & \multicolumn{5}{c}{Accuracy (\%)} & \multicolumn{5}{c}{Steps} & \multicolumn{5}{c}{Cost (m\$)} \\
\cmidrule(lr){2-6}\cmidrule(lr){7-11}\cmidrule(lr){12-16}
Task set & CA & OD & OD$_1$ & OD$_2$ & OD$_3$ & CA & OD & OD$_1$ & OD$_2$ & OD$_3$ & CA & OD & OD$_1$ & OD$_2$ & OD$_3$ \\
\midrule
AW \textsc{normal}    & 83.3 & 84.5 & 83.9 & 82.7 & 85.7 & 13.9 & 5.8 & 5.8 & 5.9 & 5.9 &  8.91 &  8.18 &  8.15 &  8.58 &  8.73 \\
AW \textsc{challenge} & 62.8 & 68.8 & 70.3 & 71.0 & 70.3 & 18.1 & 7.3 & 7.4 & 7.5 & 7.5 & 13.70 & 11.39 & 11.59 & 12.11 & 12.62 \\
\textsc{Financial}    & 79.9 & 79.9 & 77.4 & 75.2 & 67.4 &  3.5 & 2.3 & 2.8 & 2.2 & 2.8 &  4.02 &  2.89 &  3.64 &  2.99 &  3.48 \\
\textsc{Location}     & 87.4 & 85.3 & 85.6 & 85.9 & 85.7 &  5.6 & 4.1 & 4.4 & 3.8 & 4.3 &  6.46 &  6.10 &  6.31 &  5.98 &  7.13 \\
\textsc{Repository}   & 67.8 & 63.2 & 69.4 & 62.5 & 69.3 & 10.9 & 4.0 & 3.8 & 4.8 & 3.6 & 19.86 & 10.02 & 10.37 & 14.18 & 10.18 \\
\textsc{3D Design}    & 63.2 & 73.7 & 68.4 & 68.4 & 63.2 &  9.7 & 2.9 & 3.0 & 3.8 & 3.0 &  5.42 &  4.25 &  4.49 &  5.53 &  4.66 \\%
 
\bottomrule
\end{tabular}
\caption{Rewrites of the fusion instruction, on Gemma-4-31B, one run per configuration, over the AppWorld (AW) splits and MCP-Universe domains of Section~\ref{sec:setup}, abbreviated in the row labels by their first word. CA = \baselinename{} and OD = \systemname{} under the wording used throughout the paper, both the runs of Table~\ref{tab:baseline_suite}; OD$_1$, OD$_2$, OD$_3$ = the three rewrites, in increasing order of departure from that wording. Metrics and pricing are as in Table~\ref{tab:aggregate_results}; \emph{Steps} is the mean model calls per task.}
\label{tab:paraphrase}
\end{table}

\subsection{A One-Line Version of the Instruction}
\label{sec:oneline}

To see the effect of eager-ready fusion's procedure, we give \baselinename{} only the criterion it follows, as a single instruction in place of its step policy: \emph{batch as many operations as possible into one code block; stop when deciding what to do next requires inspecting an intermediate result}.
On AppWorld and \textsc{Financial Analysis} this One-line rule costs less than \systemname{} on Gemma-4-31B but is less accurate: $76.2$ and $57.3$ against $84.5$ and $68.8$ TGC on the two AppWorld splits, and $70.8$ against $79.9$ AE, below even \baselinename{} ($83.3$, $62.8$, and $79.9$); on the other three domains the two are within $5.3$~AE (Table~\ref{tab:baseline_suite}).
The criterion alone keeps the saving, but without the procedure that carries it out, it loses the accuracy that \baselinename{} keeps.

\section{Conclusion}

Which operations a tool-use agent may commit together is decided by \emph{observation dependency}: an operation is ready only once the model can determine how it uses the intermediate results it depends on.
\systemname{} applies that criterion as a prompt-only step-construction rule, fusing what past observations already resolve and deferring the rest.
It takes fewer steps than \baselinename{}, which cuts per-task cost in most settings at a limited loss of accuracy, and commits fewer over-fusions than an agent that fuses regardless (Section~\ref{sec:evaluation}).

\section*{Ethics Statement}

\paragraph{Benchmarks, licenses, and data.}
We evaluate on AppWorld~\citep{trivedi2024appworld} and MCP-Universe~\citep{mcpuniverse2025}, both released under the Apache License 2.0, and use them consistently with their intended research use; the code we release builds on both and is released under the same license.
All API calls were issued by the authors; no end-user data was collected or processed.

\paragraph{Potential risks.}
Reducing inference cost for tool-use agents lowers the barrier to deploying autonomous agents that act on user accounts (e.g., email, calendars, payments).
\systemname{} does not change the safety properties of the underlying model or scaffolding, and failure modes such as silent mis-execution after fusing past an unobserved result (Section~\ref{sec:challenges}) can cause side effects in stateful environments if deployed without appropriate guardrails such as dry-run previews, per-action confirmation for sensitive operations, and human-in-the-loop review for high-stakes tasks.

\section*{Reproducibility Statement}

All code, prompts, decoding settings, and analysis scripts used to produce the reported
results, including both parts of the fusion detector and its recorded verdicts, are in
our anonymized repository at \url{https://anonymous.4open.science/r/odfuse-anon-B865/};
the de-anonymized link will be added to the camera-ready version.
Appendix~\ref{app:benchmark_details} gives the model versions, decoding settings, and step
limits of every run, and every way our harness differs from the released benchmarks.

Two parts of MCP-Universe need care to reproduce. \textsc{Location Navigation} queries
live mapping and routing services, both through the agent's tools and for the ground
truth of its elevation checks, so we score every method against the same recorded tool
responses. Each domain also reaches its service through a separate tool server that the
harness launches by name, without a version; our release pins a version for every such
server, though the runs reported here predate that pinning.

\section*{AI Use Statement}

We used generative AI tools for the following tasks for which ICLR requires disclosure:
developing conceptual frameworks, proposing and refining hypotheses, designing and
giving feedback on research methodology, implementing methods, cleaning and
reformatting experimental data, supporting qualitative analysis of agent trajectories,
and interpreting results. An LLM judge is also part of the fusion detector, deciding
the over-fusions and under-fusions its rules do not settle (Appendix~\ref{app:odv}). We did
not use them to generate synthetic data, to formulate or prove mathematical claims, or
for translation.

We reviewed the AI-assisted work before relying on it: generated code was run against
the benchmarks' own evaluators, and every reported number is regenerated from raw
per-call logs by the released analysis scripts. The fusion detector uses the judge's
verdicts as recorded, and they are released with the code. We take full responsibility for all
content of this paper, including text, code, and figures produced with the aid of
generative AI.

\bibliographystyle{iclr2027_conference}
\bibliography{custom}

\appendix
\clearpage

\clearpage
\section{Additional Evaluation Results}
\label{app:additional_results}
\suppressfloats[t]

\begin{figure}[t]
  \centering
  \includegraphics[width=\textwidth]{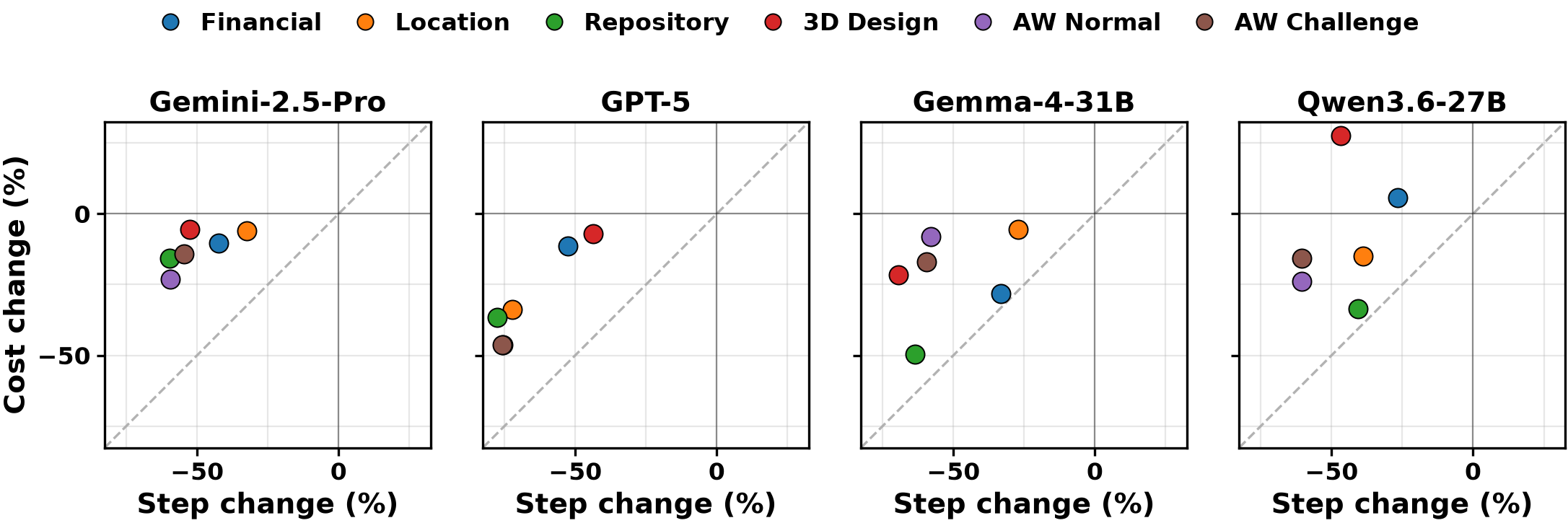}
  \caption{Change in step count (\%) versus change in cost (\%) of \systemname{} relative to \baselinename{}, one point per task set, one panel per backbone, all on the same axes; negative values are savings. Above the dashed $y=x$, cost fell by less than the step count did, so the per-step cost rose; above $y=0$, cost rose. On GPT-5, the two AppWorld points overlap.}
  \label{fig:step-cost}
\end{figure}

\begin{figure}[t]
  \centering
  \begin{subfigure}[b]{\textwidth}
    \centering
    \includegraphics[width=\textwidth]{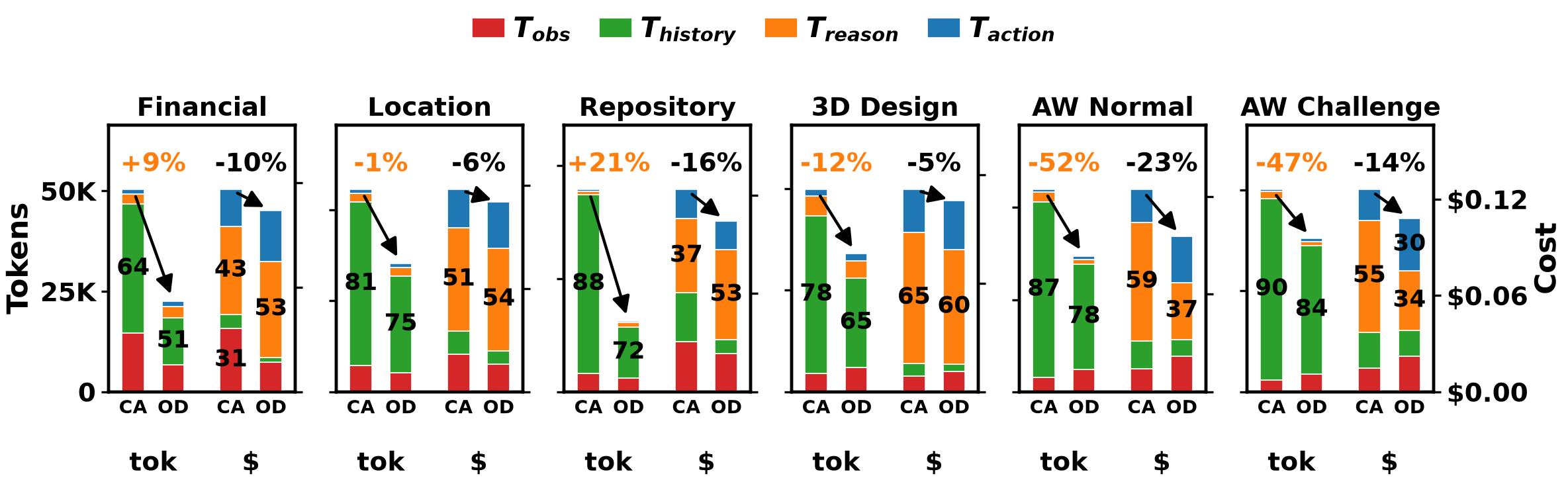}
    \caption{Gemini-2.5-Pro}
    \label{fig:cost-reduction-gemini}
  \end{subfigure}

  \vspace{0.4em}

  \begin{subfigure}[b]{\textwidth}
    \centering
    \includegraphics[width=\textwidth]{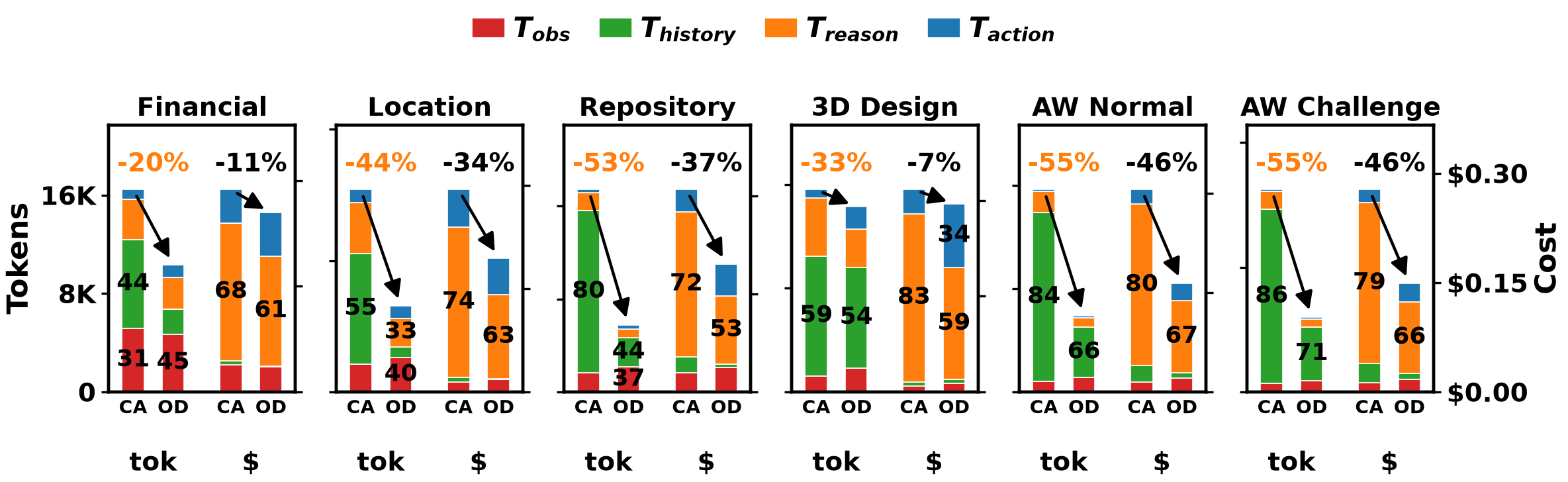}
    \caption{GPT-5}
    \label{fig:cost-reduction-gpt}
  \end{subfigure}
  \caption{Token volume (\textbf{tok}, left axis) and monetary cost (\textbf{\$}, right axis) per task set for \baselinename{} (CA) versus \systemname{} (OD), for the two proprietary backbones: (a)~Gemini-2.5-Pro and (b)~GPT-5. Each task set has its own vertical scale, so compare bar heights only within a task set; the axis values shown belong to the leftmost (tokens) and rightmost (cost) task sets. Each bar stacks the four token categories in the legend ($T_{\mathrm{obs}}$, $T_{\mathrm{history}}$, $T_{\mathrm{reason}}$, $T_{\mathrm{action}}$); inline numbers give a category's share of that bar (only $\geq$30\% labeled). Black arrows trace the CA$\rightarrow$OD change for the token bars (left pair) and the cost bars (right pair) within each task set. Above each pair, the orange number is the change in $T_{\mathrm{reason}}$ alone, the largest share of each cost bar, and the black number is the change in total cost. The two open-weight backbones are not broken down here; their per-configuration scores, costs, and step counts are in Table~\ref{tab:per_config}. Averaged over the six task sets with equal weight, $T_{\mathrm{reason}}$ is $5$--$17\%$ of \baselinename{}'s token volume but $52$--$76\%$ of its cost.}
  \label{fig:cost-reduction}
\end{figure}

Table~\ref{tab:per_config} gives the score, cost, and step count of \baselinename{} and \systemname{} in each of the 24 configurations, which Sections~\ref{sec:q_cost} and~\ref{sec:q_accuracy} summarize. Figure~\ref{fig:step-cost} plots each configuration's change in steps against its change in cost, and Figure~\ref{fig:cost-reduction} breaks the cost of the two proprietary backbones down by token category; both support Section~\ref{sec:q_reasoning}.

\begin{table}[h]
\footnotesize
\centering
\setlength{\tabcolsep}{2pt}
\resizebox{\textwidth}{!}{%
\begin{tabular}{llrrrrrrrrr}
\toprule
 & & & \multicolumn{3}{c}{Score (\%)} & \multicolumn{3}{c}{Cost (m\$/task)} & \multicolumn{2}{c}{Steps} \\
\cmidrule(lr){4-6}\cmidrule(lr){7-9}\cmidrule(lr){10-11}
Backbone & Task set & $N$ & \Baselinename{} & \systemname{} & $\Delta$pp & \Baselinename{} & \systemname{} & $\Delta\%$ & \Baselinename{} & \systemname{} \\
\midrule
Gemini-2.5-Pro & AW \textsc{normal}     & 168 & 79.8 & 75.6 & $-4.2$ & 103.47 & 79.48 & $-23.2$ & 15.79 & 6.39 \\
               & AW \textsc{challenge}  & 417 & 52.0 & 53.7 & $+1.7$ & 125.98 & 108.11 & $-14.2$ & 19.85 & 9.00 \\
               & \textsc{Financial}     & 40  & 72.7 & 72.1 & $-0.6$ & 58.03 & 52.07 & $-10.3$ & 4.60 & 2.65 \\
               & \textsc{Location}      & 35  & 81.7 & 78.3 & $-3.4$ & 97.91 & 91.97 & $-6.1$ & 9.46 & 6.40 \\
               & \textsc{Repository}    & 28  & 65.1 & 60.8 & $-4.3$ & 123.36 & 104.09 & $-15.6$ & 11.18 & 4.50 \\
               & \textsc{3D Design}     & 19  & 68.4 & 71.1 & $+2.6$ & 74.61 & 70.52 & $-5.5$ & 8.89 & 4.21 \\
\cmidrule(lr){2-11}
GPT-5          & AW \textsc{normal}     & 168 & 82.1 & 81.0 & $-1.2$ & 203.76 & 109.67 & $-46.2$ & 19.96 & 4.89 \\
               & AW \textsc{challenge}  & 417 & 68.8 & 71.9 & $+3.1$ & 277.58 & 149.20 & $-46.2$ & 26.15 & 6.34 \\
               & \textsc{Financial}     & 40  & 64.7 & 67.2 & $+2.5$ & 47.89 & 42.42 & $-11.4$ & 2.85 & 1.35 \\
               & \textsc{Location}      & 35  & 84.6 & 82.1 & $-2.6$ & 78.46 & 51.99 & $-33.7$ & 4.51 & 1.26 \\
               & \textsc{Repository}    & 28  & 52.8 & 65.4 & $+12.6$ & 164.93 & 104.42 & $-36.7$ & 9.11 & 2.04 \\
               & \textsc{3D Design}     & 19  & 73.7 & 76.3 & $+2.6$ & 169.08 & 157.29 & $-7.0$ & 7.37 & 4.16 \\
\cmidrule(lr){2-11}
Gemma-4-31B    & AW \textsc{normal}     & 168 & 83.3 & 84.5 & $+1.2$ & 8.91 & 8.18 & $-8.2$ & 13.88 & 5.82 \\
               & AW \textsc{challenge}  & 417 & 62.8 & 68.8 & $+6.0$ & 13.70 & 11.39 & $-16.9$ & 18.06 & 7.30 \\
               & \textsc{Financial}     & 40  & 79.9 & 79.9 & $+0.0$ & 4.02 & 2.89 & $-28.1$ & 3.45 & 2.30 \\
               & \textsc{Location}      & 35  & 87.4 & 85.3 & $-2.0$ & 6.46 & 6.10 & $-5.5$ & 5.57 & 4.06 \\
               & \textsc{Repository}    & 28  & 67.8 & 63.2 & $-4.6$ & 19.86 & 10.02 & $-49.6$ & 10.86 & 3.96 \\
               & \textsc{3D Design}     & 19  & 63.2 & 73.7 & $+10.5$ & 5.42 & 4.25 & $-21.4$ & 9.68 & 2.95 \\
\cmidrule(lr){2-11}
Qwen3.6-27B    & AW \textsc{normal}     & 168 & 72.6 & 84.5 & $+11.9$ & 43.89 & 33.42 & $-23.9$ & 15.49 & 6.10 \\
               & AW \textsc{challenge}  & 417 & 51.1 & 75.3 & $+24.2$ & 61.87 & 52.09 & $-15.8$ & 20.22 & 7.96 \\
               & \textsc{Financial}     & 40  & 64.2 & 69.1 & $+4.9$ & 15.13 & 15.99 & $+5.7$ & 3.58 & 2.62 \\
               & \textsc{Location}      & 35  & 85.2 & 83.6 & $-1.6$ & 31.11 & 26.44 & $-15.0$ & 7.66 & 4.69 \\
               & \textsc{Repository}    & 28  & 71.6 & 68.2 & $-3.3$ & 75.53 & 50.18 & $-33.6$ & 14.21 & 8.43 \\
               & \textsc{3D Design}     & 19  & 60.5 & 60.5 & $+0.0$ & 43.31 & 55.24 & $+27.5$ & 10.68 & 5.68 \\%
 
\bottomrule
\end{tabular}%
}
\caption{All 24 configurations. Score is TGC on AppWorld and AE on MCP-Universe; cost is milli-USD per task on the ideal prompt-cache basis of Table~\ref{tab:token_pricing}. A step is one model call.}
\label{tab:per_config}
\end{table}

\subsection{Cost Under Three Billing Regimes}
\label{app:pricing_regimes}

Cost throughout this paper assumes an ideal prompt cache, billing every repeated prefix at
the cached-input rate of Table~\ref{tab:token_pricing}. Table~\ref{tab:pricing_regimes}
re-bills the same trajectories at what the providers charged and with the cache disabled:
on the two API backbones, \systemname{}'s savings under the charged price equal or exceed
the reported one in $11$ of $12$ configurations (mean $-21.3\%$ to $-28.1\%$), and with the
cache off \systemname{} is cheaper in $23$ of $24$ (mean $-29.6\%$).

\begin{table}[t]
\small
    \centering
    \begin{tabular}{cccc}
    \toprule
         & $T_{\mathrm{obs}}$ & $T_{\mathrm{history}}$ & \begin{tabular}{c}$T_{\mathrm{reason}}$\\\&\\$T_{\mathrm{action}}$\end{tabular} \\
     \midrule
        GPT-5 & 1.25 & 0.125 & 10 \\
        GPT-5.2 & 1.75 & 0.175 & 14 \\
        Gemini-2.5-Pro & 1.25 & 0.125 & 10 \\
        Gemini-3-Pro-Preview & 2 & 0.2 & 12  \\
        Claude-Sonnet-4.5 & 3 & 0.3 & 15  \\
        Claude-Opus-4.5 & 5 & 0.5 & 25 \\
     \midrule
        Gemma-4-31B & 0.130 & 0.065 & 0.40 \\
        Qwen3.6-27B & 0.31 & 0.15 & 2.55 \\
     \bottomrule
    \end{tabular}
    \caption{Unit pricing (USD per 1M tokens) for recent frontier LLMs, across four token categories: new input ($T_{\mathrm{obs}}$), cached input ($T_{\mathrm{history}}$), visible output ($T_{\mathrm{action}}$), and hidden output ($T_{\mathrm{reason}}$). The first six rows are vendor rate cards, as of 2026-05-22. Uniform proportional changes to all token-category rates for a backbone preserve relative cost comparisons. The last two rows are open-weight backbones served by us, so they have no vendor card: they are priced at the OpenRouter median among the providers that support prompt caching, sampled 2026-05-21 for Gemma-4-31B and 2026-07-12 for Qwen3.6-27B. Those two rows are what every open-weight cost cell in this paper is computed from.}
    \label{tab:token_pricing}
\end{table}

\begin{table}[t]
\footnotesize
\centering
\setlength{\tabcolsep}{2pt}
\resizebox{\textwidth}{!}{%
\begin{tabular}{l@{\hspace{6pt}} rrrr @{\hspace{8pt}} rrrr @{\hspace{8pt}} rr @{\hspace{8pt}} rr}
\toprule
 & \multicolumn{4}{c}{Gemini-2.5-Pro} & \multicolumn{4}{c}{GPT-5} & \multicolumn{2}{c}{Gemma-4-31B} & \multicolumn{2}{c}{Qwen3.6-27B} \\
\cmidrule(lr){2-5}\cmidrule(lr){6-9}\cmidrule(lr){10-11}\cmidrule(lr){12-13}
Task set & ideal & billed & off & hit & ideal & billed & off & hit & ideal & off & ideal & off \\
\midrule
AW-N & $-23.2$ & $-25.1$ & $-32.5$ & 58.0 & $-46.2$ & $-52.3$ & $-56.4$ & 66.8 & $-8.2$ & $-18.1$ & $-23.9$ & $-30.2$ \\
AW-C & $-14.2$ & $-15.5$ & $-23.5$ & 64.1 & $-46.2$ & $-54.3$ & $-56.8$ & 69.1 & $-16.9$ & $-25.4$ & $-15.8$ & $-24.2$ \\
Fin & $-10.3$ & $-23.5$ & $-30.8$ & 54.5 & $-11.4$ & $-16.3$ & $-20.2$ & 77.2 & $-28.1$ & $-35.3$ & $+5.7$ & $-3.7$ \\
Loc & $-6.1$ & $-14.5$ & $-23.8$ & 67.5 & $-33.7$ & $-37.1$ & $-42.4$ & 81.1 & $-5.5$ & $-9.8$ & $-15.0$ & $-22.4$ \\
Repo & $-15.6$ & $-33.9$ & $-53.9$ & 79.0 & $-36.7$ & $-42.9$ & $-55.4$ & 92.9 & $-49.6$ & $-58.0$ & $-33.6$ & $-37.3$ \\
3D & $-5.5$ & $-15.4$ & $-19.4$ & 66.7 & $-7.0$ & $-6.0$ & $-8.4$ & 82.7 & $-21.4$ & $-38.0$ & $+27.5$ & $+14.8$ \\%
 
\bottomrule
\end{tabular}%
}
\caption{Per-task cost change from \baselinename{} to \systemname{} under three billing regimes, for every configuration; negative means \systemname{} is cheaper. Every entry is a percentage. Task sets are AppWorld \textsc{test\_normal} (AW-N) and \textsc{test\_challenge} (AW-C), and the MCP-Universe \textsc{Financial} (Fin), \textsc{Location} (Loc), \textsc{Repository} (Repo) and \textsc{3D Design} (3D) domains. The three regimes are \emph{ideal} (the paper's basis), \emph{billed} (from each response's cached-token count), and \emph{off} (cache disabled). \emph{hit} is the share of input tokens the provider reported serving from cache. Gemma-4-31B and Qwen3.6-27B were served on our own hardware, so no provider bill exists for them, and they have only the \emph{ideal} and \emph{off} columns, priced as in Table~\ref{tab:token_pricing}.}
\label{tab:pricing_regimes}
\end{table}

\subsection{Task-Specific Analysis: Where Each Trade-off Comes From}
\label{app:task_specific_analysis}

Beyond the aggregate trade-off, the cost--accuracy pattern varies substantially across configurations (Table~\ref{tab:per_config}). We examine four representative cases that illustrate where each method's trade-off comes from.

\paragraph{\textsc{Financial Analysis}: vs. \Baselinename{}.}
For \textsc{Financial Analysis}, cost reduction is among the smallest of the six
task sets under both proprietary backbones: second only to \textsc{3D Design} under GPT-5, and
third after \textsc{3D Design} and \textsc{Location Navigation} under Gemini-2.5-Pro. These tasks already run
few steps
(Table~\ref{tab:per_config}), so little reasoning goes to re-establishing the
objective, and there is little redundancy left to eliminate.
Accuracy splits the two backbones: $+2.5$~pp on GPT-5, $-0.6$~pp on
Gemini-2.5-Pro. The gain is worth explaining because it is not a cost effect; we
examined representative \baselinename{} failures. Many errors trace to a value the agent had
not observed: it infers or formats a date from prior assumptions, or refers in code to
an argument no observation has defined yet.
Neither shape reaches the over-fusion column of Table~\ref{tab:odv}, which counts
only a producer and a consumer placed in one step and so reads $0.00$ for \baselinename{} on
this task set; an agent that rarely fuses presumes across steps instead. These
failures demonstrate that \baselinename{} can presume past an observation even when the step
count is already low, so the check has something to catch here even though there is
little cost to save, which is what the GPT-5 gain reflects.

\paragraph{\textsc{Location Navigation}: vs. AggFuse.}
On \textsc{Location Navigation}, AggFuse reaches accuracy comparable to \systemname{} at a lower cost.
The difference comes from how the two methods handle route discovery.
\systemname{} tends to construct the route sequentially, resolving each intermediate location only after considering the previous one. AggFuse often searches for all condition-satisfying intermediate destinations in a single fused step.
This is effective because the current MCP-Universe \textsc{Location Navigation} tasks specify the constraints for each intermediate destination independently of the preceding location on the route, making these searches parallelizable.
\systemname{} under-fuses here: it issues these searches one per step, although none depends on another's result.

\paragraph{AppWorld \textsc{test\_normal}: vs. \Baselinename{}.}
AppWorld \textsc{test\_normal} on Gemini-2.5-Pro is the AppWorld configuration in which \systemname{} loses the most accuracy relative to \baselinename{} ($-4.2$~pp; Table~\ref{tab:per_config}).
Of the $134$ tasks \baselinename{} passes on this split, \systemname{} fails $16$. The fusion detector of Section~\ref{sec:challenges} finds an over-fusion in only $3$ of these $16$ tasks, a rate indistinguishable from that on the $118$ tasks both methods pass ($16$ of them).
The $16$ tasks are the long ones: \systemname{} stayed heavily fused on them, ran longer than on the tasks it passes, and still failed. We attribute the loss to how fusion changes the trajectory the agent plans, which the observation-dependency criterion does not cover.

\paragraph{\textsc{3D Design}: vs. \Baselinename{}.}
The domain favors \systemname{} on three of the four backbones, by
$+2.6$~pp on Gemini-2.5-Pro and GPT-5 and $+10.5$~pp on Gemma-4-31B, and ties on
Qwen3.6-27B, while step count falls by $44$ to $70\%$.
Repeated nine times (Section~\ref{sec:repetition}), the domain gives $+3.22$~pp, ahead in seven
of nine runs ($p=0.125$), at $12.0\%$ lower cost; the difference is not significant, but
the repetition rules out an accuracy loss at the $5\%$ level ($\delta^\star=0.0$).
On the two proprietary backbones, its cost falls by less than its reasoning tokens ($5.5\%$ and $7.0\%$ against $12\%$ and $33\%$; Figure~\ref{fig:cost-reduction}), while the share of the bill spent on visible output ($T_{\mathrm{action}}$) rises from $21\%$ to $25\%$ on Gemini-2.5-Pro and from $12\%$ to $34\%$ on GPT-5.

\subsection{Why ReWOO Fails on AppWorld}
\label{app:rewoo}

ReWOO fails on AppWorld ($19.0$ and $12.5$ TGC in Table~\ref{tab:baseline_suite}) because its planner writes one plan from the task alone and never sees a tool result, a limitation its authors note for environments the planner knows little about~\citep{xu2023rewoo}.
It cannot plan by observing: it cannot page through a listing until the results run out, or open each item it finds.
None of its $585$ AppWorld plans call an API inside a loop, and the two that read past the first page request five pages fixed in advance.
AppWorld tasks are mostly of this kind, since $523$ of the $585$ reference solutions call an API they already used, and ReWOO's pass rate falls from $88.9\%$ on tasks solved in at most six calls to $4.4\%$ on those that need more than thirty (\baselinename{}: $94.4\%$ and $60.4\%$).
MCP-Universe questions mostly name what to fetch, so a fixed plan loses less there.

\subsection{Which Steps \systemname{} Saves}
\label{app:step_sources}

Table~\ref{tab:step_sources} splits the steps \systemname{} saves in each configuration by what those steps did.
The saved steps do not appear in \systemname{}'s runs, so the table compares counts: each step of both methods is labeled by the tool calls in the code it ran, and the entry for a label is \baselinename{}'s steps per task with that label minus \systemname{}'s.
A failed step is labeled Failed whatever it called, and a step with calls of several kinds counts equally toward each, so one that logs in and then looks up adds half a step to Login and half to Lookup.
Splitting such a step in proportion to its distinct APIs of each kind, or crediting it wholly to its first or last call, instead moves at most $0.57$ steps per task among Docs, Login, Lookup and Write, and no share cited in Section~\ref{sec:q_cost} by more than $2.5$~pp.
For logging in, lookups, and writes, the two methods call about as many distinct APIs, at most $0.5$ apart per task.

\begin{table}[t]
\footnotesize
\centering
\setlength{\tabcolsep}{3.5pt}
\begin{tabular}{llrrrrrrrr}
\toprule
 & & & \multicolumn{7}{c}{Split by what the step did} \\
\cmidrule(lr){4-10}
Backbone & Task set & Saved & Docs & Login & Lookup & Write & Submit & No call & Failed \\
\midrule
Gemini-2.5-Pro & AW \textsc{normal}    & 9.40 & 3.36 & 2.08 & 1.49 & 0.80 & 0.73 & 0.67 & 0.27 \\
               & AW \textsc{challenge} & 10.85 & 3.50 & 2.32 & 2.24 & 1.16 & 0.84 & 0.51 & 0.27 \\
               & \textsc{Financial}    & 1.95 & -- & -- & 0.57 & -- & 0.23 & 1.27 & $-0.12$ \\
               & \textsc{Location}     & 3.06 & -- & -- & 4.09 & -- & 0.31 & $-0.97$ & $-0.37$ \\
               & \textsc{Repository}   & 6.68 & -- & -- & 2.86 & 3.43 & 0.93 & $-0.11$ & $-0.43$ \\
               & \textsc{3D Design}    & 4.68 & -- & -- & 0.08 & 4.18 & 0.95 & $-0.32$ & $-0.21$ \\
\cmidrule(lr){2-10}
GPT-5          & AW \textsc{normal}    & 15.08 & 6.80 & 2.10 & 2.37 & 1.17 & 0.85 & 1.74 & 0.05 \\
               & AW \textsc{challenge} & 19.81 & 9.41 & 2.42 & 4.14 & 1.39 & 0.80 & 1.78 & $-0.12$ \\
               & \textsc{Financial}    & 1.50 & -- & -- & 0.72 & -- & 0.60 & 0.23 & $-0.05$ \\
               & \textsc{Location}     & 3.26 & -- & -- & 2.23 & -- & 0.69 & 0.43 & $-0.09$ \\
               & \textsc{Repository}   & 7.07 & -- & -- & 3.16 & 3.73 & 0.50 & 0.36 & $-0.68$ \\
               & \textsc{3D Design}    & 3.21 & -- & -- & 0.42 & 4.68 & 0.63 & 0.00 & $-2.53$ \\
\cmidrule(lr){2-10}
Gemma-4-31B    & AW \textsc{normal}    & 8.06 & 3.05 & 1.84 & 1.29 & 0.32 & 0.83 & 0.29 & 0.44 \\
               & AW \textsc{challenge} & 10.76 & 3.95 & 2.25 & 2.13 & 0.69 & 0.85 & 0.13 & 0.75 \\
               & \textsc{Financial}    & 1.15 & -- & -- & 0.70 & -- & 0.15 & 0.35 & $-0.05$ \\
               & \textsc{Location}     & 1.51 & -- & -- & 1.23 & -- & 0.26 & 0.23 & $-0.20$ \\
               & \textsc{Repository}   & 6.89 & -- & -- & 3.02 & 3.02 & 0.71 & 0.00 & 0.14 \\
               & \textsc{3D Design}    & 6.74 & -- & -- & 0.32 & 5.68 & 0.79 & $-0.11$ & 0.05 \\
\cmidrule(lr){2-10}
Qwen3.6-27B    & AW \textsc{normal}    & 9.39 & 3.35 & 1.82 & 1.71 & 1.01 & 0.74 & 0.43 & 0.33 \\
               & AW \textsc{challenge} & 12.26 & 4.80 & 2.16 & 2.63 & 1.12 & 0.75 & 0.25 & 0.55 \\
               & \textsc{Financial}    & 0.95 & -- & -- & 0.42 & -- & 0.12 & 0.42 & $-0.03$ \\
               & \textsc{Location}     & 2.97 & -- & -- & 2.54 & -- & 0.06 & 0.29 & 0.09 \\
               & \textsc{Repository}   & 5.79 & -- & -- & 1.27 & 3.27 & 0.14 & 0.14 & 0.96 \\
               & \textsc{3D Design}    & 5.00 & -- & -- & $-0.05$ & 4.00 & 0.37 & $-0.11$ & 0.79 \\%
 
\bottomrule
\end{tabular}
\caption{Steps per task that \systemname{} saves over \baselinename{} (\emph{Saved}, the difference between the two step columns of Table~\ref{tab:per_config} before rounding), split by what each step did. \emph{Docs}: reading AppWorld's API documentation. \emph{Login}: fetching an account password or logging in to an app. \emph{Lookup}: a call that only reads (on AppWorld, an API documented as a GET request; on MCP-Universe, a tool that returns data without changing anything). \emph{Write}: any other call. \emph{Submit}: a step whose only call submits the answer. \emph{No call}: a step that calls no tool. \emph{Failed}: a step whose code raised or whose tool returned an error. Entries sum to Saved up to rounding; a negative entry means \systemname{} spends more such steps, and a dash marks a kind of call neither method made.}
\label{tab:step_sources}
\end{table}

\subsection{Fusing Up to Everything the Rule Allows}
\label{app:plan_to_end}

\rev{Section~\ref{sec:operation_fusion} explains why \systemname{} stops at eager-ready fusion (Figure~\ref{fig:fusion_cost}).
To measure the alternative, we ran a variant of \systemname{} whose first phase asks, at every step, for the plan of every remaining operation through task completion, a label on each dependency (it needs an observation, or code can resolve it), and every operation whose chain back to observed results code can resolve, if/else branches included; the rest of the instruction is unchanged.
With Gemma-4-31B, each task ran under \systemname{} and the variant, and the fusion detector (Appendix~\ref{app:odv}) counted both (Table~\ref{tab:plan_to_end}).
The variant scores lower than \systemname{} on all six task sets and costs more on four; it is cheaper only on \textsc{Location Navigation}, whose waypoint searches do not depend on each other's results.
It removes part of the under-fusions \systemname{} leaves on five of the six task sets, but it over-fuses more often on four of them.}

\begin{table}[ht]
\footnotesize
\centering
\setlength{\tabcolsep}{3pt}
{\revcolor %
\begin{tabular}{l @{\hspace{9pt}} rr @{\hspace{9pt}} rr @{\hspace{9pt}} rr @{\hspace{9pt}} r @{\hspace{9pt}} rr @{\hspace{9pt}} rr}
\toprule
 & \multicolumn{2}{c}{Score} & \multicolumn{2}{c}{Cost (m\$)} & \multicolumn{2}{c}{Steps} & Reasoning & \multicolumn{2}{c}{Under-fusion} & \multicolumn{2}{c}{Over-fusion} \\
\cmidrule(lr){2-3}\cmidrule(lr){4-5}\cmidrule(lr){6-7}\cmidrule(lr){9-10}\cmidrule(lr){11-12}
Task set & OD & PE & OD & PE & OD & PE & PE vs OD & OD & PE & OD & PE \\
\midrule
AW \textsc{normal}     & 81.5 & 79.2 & 8.00 & 9.98 & 5.71 & 5.69 & $+39\%$ & 1.70 & 1.20 & 0.10 & 0.46 \\
AW \textsc{challenge}  & 67.9 & 61.4 & 12.01 & 13.79 & 7.49 & 6.97 & $+36\%$ & 2.49 & 1.80 & 0.13 & 0.72 \\
\textsc{Financial}     & 79.9 & 69.9 & 2.85 & 2.87 & 2.35 & 1.90 & $+1\%$ & 0.57 & 0.33 & 0.10 & 0.20 \\
\textsc{Location}      & 83.6 & 82.8 & 6.26 & 4.90 & 4.06 & 2.60 & $-11\%$ & 1.83 & 0.43 & 0.17 & 0.66 \\
\textsc{Repository}    & 66.9 & 57.9 & 12.02 & 13.32 & 4.43 & 3.54 & $+29\%$ & 2.61 & 1.14 & 0.43 & 0.39 \\
\textsc{3D Design}     & 73.7 & 71.1 & 4.04 & 6.86 & 2.79 & 4.11 & $+52\%$ & 0.42 & 1.05 & 0.00 & 0.00 \\%
 
\bottomrule
\end{tabular}}
\caption{\rev{\systemname{} (OD) against the variant that plans every remaining operation at every step and fuses everything the observation-dependency rule allows (PE), with Gemma-4-31B. Score is TGC for AppWorld (AW) and AE for MCP-Universe, in \%; Cost is m\$ (milli-USD) per task; Steps, Under-fusion and Over-fusion are per task, the fusions counted by the fusion detector (Appendix~\ref{app:odv}); Reasoning is PE's reasoning tokens per task relative to OD's.}}
\label{tab:plan_to_end}
\end{table}

\clearpage

\section{Detecting Over-fusion and Under-fusion}
\label{app:odv}

\subsection{How the Detector Works}
\label{appendix:detector}

\begin{figure}[!ht]
\centering
\providecommand{\q}{\textquotesingle}
\providecommand{\odcvcode}[1]{{\setlength{\fboxsep}{1.5pt}%
  \colorbox{codeBg}{\parbox[t]{\dimexpr\linewidth-3pt\relax}{%
    \figFontPanelCode\color{codeFg}#1}}}}
\providecommand{\odcvhead}[1]{{\figFontTask\color{stepDesc}\textbf{#1}}\par\vspace{2pt}}
\providecommand{\odcvnote}[1]{\par\vspace{1pt}\rightskip=0pt plus 1fil\relax
  {\figFontTask\color{stepDesc}#1}\par\vspace{3pt}}
\providecommand{\odcvbind}[1]{{\setlength{\fboxsep}{0.7pt}%
  \colorbox{odObsFill}{\strut#1}}}
\providecommand{\odcvbad}[1]{{\setlength{\fboxsep}{0.7pt}%
  \colorbox{odHoleFill}{\strut\textcolor{odHoleText}{#1}}}}
\providecommand{\odcvsub}[1]{{\figFontTask\color{stepMeta}\textit{#1}}\par\vspace{1pt}}

\setlength{\tabcolsep}{4pt}
\begin{tabular}{@{}p{0.485\textwidth}p{0.485\textwidth}@{}}
\toprule
\multicolumn{2}{@{}l@{}}{\odcvhead{(a) What the rules use}}\\[-2pt]
\odcvsub{Each result, as the tool documentation describes it}
\odcvcode{search\_songs(query) $\to$ [\{"song\_id": 1, ...\}, ...]}
\odcvnote{A \textbf{list}, ranked by relevance to the query;
  \texttt{song\_id} is an identifier.}
\odcvcode{show\_song(song\_id) $\to$ \{"album\_id": 1, ...\}}
\odcvnote{\textbf{One} song; \texttt{album\_id} is an identifier.}
\odcvcode{show\_venmo\_balance() $\to$ \{"venmo\_balance": 12.5\}}
\odcvnote{\textbf{One} number.}
\odcvcode{show\_note(note\_id) $\to$ \{"content": "...", ...\}}
\odcvnote{\texttt{content} is free text with no documented format.}
&
\odcvsub{Operations on a path from a result to a later call}
{\figFontTask\color{stepDesc}%
\renewcommand{\arraystretch}{1.15}%
\begin{tabular}{@{}p{0.44\linewidth}@{\hspace{6pt}}p{0.52\linewidth}@{}}
\textbf{Operation} & \textbf{Needs an observation} \tabularnewline
\raggedright a field of one result, \texttt{r["album\_id"]} & no \tabularnewline
\texttt{for x in results} & no \tabularnewline
arithmetic, \texttt{len} & no \tabularnewline
\texttt{results[0]} & \raggedright yes; if the documentation fixes an order,
  the judge decides \tabularnewline
\raggedright first match, \texttt{next(...)} & \raggedright yes, unless it
  matches on an identifier \tabularnewline
\raggedright\texttt{max}, a filter, \texttt{if x < c} & \raggedright no if its
  constants were known; else the judge \tabularnewline
parsing free text & yes \tabularnewline
anything else & an LLM judge decides \tabularnewline
\end{tabular}}
\odcvnote{A constant is known when it appears in the task, the
  documentation, or an earlier output. A criterion carried over from the
  task's meaning, such as ``the latest'' becoming
  \texttt{max(key=created\_at)}, goes to the judge.}
\\
\midrule
\odcvhead{(b) Over-fusion: inside one step}
\odcvsub{Task: ``Like the Beatles' song Yesterday.''}
\odcvcode{songs = spotify.search\_songs(\\
  \hspace*{1.2em}query=\q{}Yesterday\q{})\\
  spotify.like\_song(song\_id=\\
  \hspace*{1.2em}songs\odcvbad{[0]}["song\_id"])}
\odcvnote{Path: the unobserved list $\to$ \texttt{[0]} $\to$
  \texttt{like\_song}'s argument. The list is ranked by relevance, but the
  task asks for the Beatles' version: \textcolor{odHoleText}{\textbf{over-fusion}}.}
\odcvsub{Task: ``If my Venmo balance is below 50, add 50.''}
\odcvcode{bal = venmo.show\_venmo\_balance()[\\
  \hspace*{1.2em}"venmo\_balance"]\\
  if bal < 50:\\
  \hspace*{1.2em}venmo.add\_to\_venmo\_balance(\\
  \hspace*{2.4em}amount=50, payment\_card\_id=card\_id)}
\odcvnote{Path: the unobserved balance $\to$ \texttt{< 50} $\to$ whether
  \texttt{add\_to\_venmo\_balance} runs. The \texttt{50} is in the task:
  \textbf{no over-fusion}.}
&
\odcvhead{(c) Under-fusion: between two steps}
\odcvcode{\# step 1\\
  song = spotify.show\_song(song\_id=sid)\\
  print(song)\\
  \# step 2\\
  spotify.show\_album(album\_id=\odcvbind{17})}
\odcvnote{Step 2 copies the \texttt{17} out of step 1's output. It is a field of
  the one song printed, which code could have read as
  \texttt{song["album\_id"]}, so step 2 could have joined step 1:
  \textcolor{odHoleText}{\textbf{under-fusion}}.}
\odcvcode{\# step 1\\
  songs = spotify.search\_songs(query=\q{}Yesterday\q{})\\
  print(songs)\\
  \# step 2\\
  spotify.like\_song(song\_id=\odcvbind{16})}
\odcvnote{The \texttt{16} is one of several songs printed; picking the Beatles'
  one needs the observation, as in (b): \textbf{no under-fusion}.}
\\
\bottomrule
\end{tabular}

\caption{Fusion-detector rules and examples. (a) Representative rules for deciding whether an operation requires observing a result; Appendix~\ref{appendix:detector} gives the full rules. (b) Over-fusion within a step. (c) Under-fusion across a step boundary. All steps are illustrative.}
\label{fig:odv_catalog_example}
\end{figure}

\vspace{2pt}
\noindent \textbf{Overview.}
The fusion detector asks whether later API calls could have been written without observing preceding results, both within a step and across step boundaries. It follows each path along which an API result reaches a later API call, either as an argument of that call or through the condition that decides whether, or how often, the call runs; across steps, it also tracks values copied from an earlier output as literals. The operations along the path, or the operation needed to select a copied value, determine whether the result needs to be observed (Figure~\ref{fig:odv_catalog_example}). Over-fusion and under-fusion are the same analysis
started from different results: inside a step, from the results the model has not yet
observed; at a stop between two steps, from the results the earlier step printed. We run
it on the trajectories of \baselinename{}, AggFuse, and \systemname{} on the six task sets
\rev{with each of the four backbones; Table~\ref{tab:odv} reports Gemini-2.5-Pro, and
Appendix~\ref{app:boundary_placement} reports all four}.

\vspace{2pt}
\noindent \textbf{Counting over-fusions.}
Inside a step, the sources are the results the step itself receives. A result counts as
already observed when an earlier step printed the result of the same call, meaning the same
API with the same literal arguments apart from the access token; a call with computed
arguments cannot be matched and counts as unobserved. A call that a path from an
unobserved result reaches through an operation needing the observation is an over-fusion,
and so is a call to an undocumented API made without a lookup. Each over-fused call counts
once per task: an agent that rewrites its program after an error writes the same call
again, and the rewrite repeats a fusion decision already counted.

\vspace{2pt}
\noindent \textbf{Counting under-fusions.}
At each stop between two tool-calling steps, the sources are the results the earlier step
printed. The under-fusion pass marks the stop under-fused when no path from those results
into the later step needs the observation. A value that the later step copies out of the
earlier step's output, written as a literal after the agent read it, is judged the same
way, by the operation code would have needed to pick it out of that output (the rules are
in our released code). The pass also marks the stop under-fused when the earlier step
printed nothing to observe, an empty result included, since code that handles both an
empty and a non-empty result can be written in advance. 
We also count stops next to AppWorld documentation lookups when both adjacent steps call a tool. Such a stop needs the observation if the later step uses an API name, documentation, or value first revealed by the lookup.
Stops after a failed step are not counted, because the next step repairs a failure that no
fusion could have anticipated. A step fails when its code raises an error or, in
MCP-Universe, when a tool returns an error message where an AppWorld API would raise; an
error the agent's own code catches and prints is not a failure. 

\vspace{2pt}
\noindent \textbf{What the documentation fixes.}
Before analyzing a trajectory, we reduce each API's documented response to whether it returns one object or a list, each field's kind (identifier, documented-format value, or free text), and any documented list ordering. These properties determine what the model can assume without observing the result.

\vspace{2pt}
\noindent \textbf{Paths.}
The analysis walks each step's code in execution order and follows values through
assignments, field reads, indexing, function calls, comparisons, and loops, into functions
the step defines and into containers the code appends to. Variables persist across steps,
as they do in the agent's runtime. A value that passes through another API call counts as
that call's result, and a path that reaches no API call is dropped.

\vspace{2pt}
\noindent \textbf{Which operations need the observation.}
An operation needs the observation when it presumes something only the result reveals. Taking a list item by position needs it when the documentation gives no order or ranks by relevance; taking the first item satisfying a condition needs it unless the condition is equality on an identifier field; and parsing free text needs it. In contrast, reading a field of a single result, iterating over a list, checking whether a result is empty, arithmetic, counting, and treating one page of a paginated list as the whole list need no observation. A selection, filter, or comparison also needs none when every constant it uses was available before the result arrived—from the task, user profile, documentation, an earlier output, or the name of an app called in the step. Otherwise, and for operations these rules do not cover, the LLM judge decides; this includes criteria carried over from the task’s meaning, such as ``the latest'' implemented as a maximum over creation time. A path needs the observation when any operation on it does. Using an undocumented API or field likewise presumes an unobserved result unless an earlier step looked up its documentation. Because MCP-Universe provides tool documentation in the first prompt, only fields that documentation leaves open count there.

\vspace{2pt}
\noindent \textbf{LLM judge.}
The judge is Claude Opus 5.5, run with no tools. Each question concerns one operation on
one path and shows the task, the documentation of the APIs involved, the code with
comments and the agent's reasoning removed, the path, and the outputs observed so far; it
does not name the agent. The judge answers whether the operation could have been written
before the result was observed. Only questions whose answer can change a count are asked,
since the others lie on a call or stop a rule has already decided. The verdicts are
recorded with the model version and released with the code.

\subsection{Where the Steps End}
\label{app:boundary_placement}

\vspace{2pt}
\noindent \textbf{Most \baselinename{} stops are unnecessary.}
Under the detector above, $1{,}383$ of the $2{,}130$ eligible \baselinename{} stops on AppWorld \textsc{test\_normal} ($64.9\%$) and $4{,}745$ of $6{,}855$ on \textsc{test\_challenge} ($69.2\%$) are under-fused \rev{with Gemini-2.5-Pro. Across the four backbones the fraction ranges from $64.9$--$87.1\%$ on AppWorld and $65.6$--$99.6\%$ on the four MCP-Universe domains.} A lower step count alone, however, does not show whether a method removes these unnecessary stops or stops that carry observations needed by the next step. \rev{Table~\ref{tab:boundary_placement} sorts the stops of the four backbones by whether the next step needs the observation, and also reports over-fused calls.}
Figure~\ref{fig:boundary_case} marks them on one task.

\begin{table}[t]
\small
\centering
\setlength{\tabcolsep}{3pt}
{\revcolor %
\begin{tabular}{l @{\hspace{8pt}} rrr @{\hspace{10pt}} rrr @{\hspace{10pt}} rrr @{\hspace{10pt}} rrr}
\toprule
 & \multicolumn{3}{c}{All stops} & \multicolumn{3}{c}{\shortstack{Needs the\\observation}} & \multicolumn{3}{c}{Under-fused} & \multicolumn{3}{c}{\shortstack{Over-fused\\calls}} \\
\cmidrule(lr){2-4}\cmidrule(lr){5-7}\cmidrule(lr){8-10}\cmidrule(lr){11-13}
Task set & CA & AF & OD & CA & AF & OD & CA & AF & OD & CA & AF & OD \\
\midrule
\multicolumn{13}{l}{\textit{Gemini-2.5-Pro}} \\
AW \textsc{normal}    & 14.79 & 6.46 & 5.39 & 4.45 & 2.12 & 2.76 & 8.23 & 0.64 & 2.06 & 0.04 & 5.78 & 0.26 \\
AW \textsc{challenge} & 18.85 & 9.56 & 8.00 & 5.06 & 3.18 & 3.54 & 11.38 & 0.99 & 3.35 & 0.16 & 10.67 & 0.55 \\
\textsc{Financial}    & 3.60 & 2.62 & 1.65 & 0.28 & 0.00 & 0.28 & 0.53 & 0.07 & 0.93 & 0.00 & 0.80 & 0.10 \\
\textsc{Location}     & 8.46 & 1.63 & 5.40 & 1.20 & 0.06 & 0.74 & 5.83 & 0.49 & 2.31 & 0.03 & 1.74 & 0.09 \\
\textsc{Repository}   & 10.18 & 1.50 & 3.50 & 0.14 & 0.04 & 0.29 & 9.18 & 0.32 & 1.96 & 0.00 & 1.14 & 0.50 \\
\textsc{3D Design}    & 7.89 & 4.26 & 3.21 & 0.37 & 0.05 & 0.32 & 6.89 & 0.16 & 1.84 & 0.00 & 1.53 & 0.00 \\
\midrule
\multicolumn{13}{l}{\textit{GPT-5}} \\
AW \textsc{normal}    & 18.96 & 3.05 & 3.89 & 2.07 & 0.03 & 2.60 & 13.25 & 0.01 & 0.95 & 0.02 & 2.04 & 0.70 \\
AW \textsc{challenge} & 25.15 & 5.84 & 5.33 & 2.74 & 0.12 & 3.19 & 18.46 & 0.04 & 1.47 & 0.03 & 3.61 & 1.67 \\
\textsc{Financial}    & 1.85 & 0.05 & 0.35 & 0.40 & 0.00 & 0.10 & 0.82 & 0.00 & 0.03 & 0.30 & 0.45 & 0.47 \\
\textsc{Location}     & 3.51 & 0.06 & 0.26 & 0.63 & 0.00 & 0.00 & 2.11 & 0.00 & 0.14 & 0.86 & 1.54 & 1.29 \\
\textsc{Repository}   & 8.11 & 0.61 & 1.04 & 0.32 & 0.00 & 0.00 & 6.36 & 0.00 & 0.11 & 0.68 & 3.29 & 2.39 \\
\textsc{3D Design}    & 6.37 & 0.58 & 3.16 & 0.37 & 0.00 & 0.21 & 5.68 & 0.00 & 0.11 & 0.05 & 1.79 & 0.42 \\
\midrule
\multicolumn{13}{l}{\textit{Gemma-4-31B}} \\
AW \textsc{normal}    & 12.88 & 4.32 & 4.82 & 3.51 & 1.80 & 2.57 & 7.93 & 0.77 & 1.83 & 0.12 & 2.58 & 0.08 \\
AW \textsc{challenge} & 17.06 & 6.25 & 6.30 & 4.40 & 2.25 & 3.20 & 10.86 & 1.14 & 2.35 & 0.12 & 5.38 & 0.13 \\
\textsc{Financial}    & 2.45 & 0.20 & 1.30 & 0.25 & 0.00 & 0.33 & 1.12 & 0.07 & 0.62 & 0.00 & 0.97 & 0.15 \\
\textsc{Location}     & 4.57 & 0.26 & 3.06 & 0.43 & 0.03 & 0.89 & 3.57 & 0.03 & 1.86 & 0.11 & 2.09 & 0.11 \\
\textsc{Repository}   & 9.86 & 0.79 & 2.96 & 0.04 & 0.00 & 0.04 & 9.43 & 0.07 & 2.68 & 0.11 & 1.46 & 0.32 \\
\textsc{3D Design}    & 8.68 & 1.11 & 1.95 & 0.37 & 0.00 & 0.32 & 7.37 & 0.00 & 0.74 & 0.00 & 1.00 & 0.00 \\
\midrule
\multicolumn{13}{l}{\textit{Qwen3.6-27B}} \\
AW \textsc{normal}    & 14.49 & 4.74 & 5.10 & 3.73 & 1.71 & 2.55 & 8.97 & 0.91 & 1.95 & 0.04 & 2.27 & 0.13 \\
AW \textsc{challenge} & 19.22 & 7.25 & 6.96 & 5.14 & 2.06 & 2.90 & 11.92 & 1.38 & 2.86 & 0.06 & 3.54 & 0.16 \\
\textsc{Financial}    & 2.58 & 0.88 & 1.62 & 0.15 & 0.00 & 0.47 & 1.07 & 0.25 & 0.65 & 0.00 & 0.75 & 0.05 \\
\textsc{Location}     & 6.66 & 1.77 & 3.69 & 0.37 & 0.09 & 0.54 & 4.31 & 0.49 & 1.89 & 0.00 & 1.74 & 0.03 \\
\textsc{Repository}   & 13.21 & 2.18 & 7.43 & 0.11 & 0.00 & 0.04 & 10.96 & 1.68 & 6.39 & 0.00 & 0.54 & 0.07 \\
\textsc{3D Design}    & 9.68 & 4.68 & 4.68 & 0.37 & 0.11 & 0.32 & 6.58 & 1.21 & 2.37 & 0.00 & 0.32 & 0.00 \\%
 
\bottomrule
\end{tabular}}
\caption{Stops and over-fused calls per task \rev{on the four backbones}, for \baselinename{} (CA), AggFuse (AF), and \systemname{} (OD)\rev{; the Gemini-2.5-Pro block counts the runs of Table~\ref{tab:odv}}. A stop \emph{needs the observation} when the next step needs what the previous step showed, and is \emph{under-fused} otherwise. The detector of Appendix~\ref{app:odv} judges the stops between two tool-calling steps and those next to an AppWorld documentation read, and counts the over-fused calls. Stops after a failed step count neither way; with the stops next to a step that calls no tool, they make up the difference to \emph{All stops}. Several observations can share one stop, so \systemname{} can need fewer stops than \baselinename{} while observing as much; an observation it skips appears as an over-fused call.}
\label{tab:boundary_placement}
\end{table}

\vspace{2pt}
\noindent \rev{\textbf{\systemname{} sits between \baselinename{} and AggFuse.}
In $22$ of the $24$ configurations, \systemname{} leaves fewer under-fused stops than \baselinename{} and commits fewer over-fused calls than AggFuse; both exceptions are on \textsc{Financial Analysis} (under-fused stops with Gemini-2.5-Pro, over-fused calls with GPT-5). On AppWorld it removes $70.6$--$92.8\%$ of \baselinename{}'s under-fused stops, and commits $94.9$--$97.5\%$ fewer over-fused calls than AggFuse with three backbones and $56.0\%$ fewer with GPT-5. With GPT-5 it removes the largest share of under-fused stops and commits the most over-fused calls of the four backbones.}

\providecommand{\bpStep}[2]{\par\vspace{1.2pt}\noindent%
  {\setlength{\fboxsep}{1.6pt}\colorbox{codeBg}{\parbox{\dimexpr\linewidth-3.2pt\relax}{\raggedright%
  {\figFontTraj\bfseries #1}~{\figFontTrajCode\color{codeFg}#2}}}}}
\providecommand{\bpProse}[2]{\par\vspace{1.2pt}\noindent%
  {\setlength{\fboxsep}{1.6pt}\colorbox{codeBg}{\parbox{\dimexpr\linewidth-3.2pt\relax}{\raggedright%
  {\figFontTraj\bfseries #1}~{\figFontTraj\color{codeFg}#2}}}}}
\providecommand{\bpDocs}[1]{\par\vspace{1.2pt}\noindent%
  {\figFontMeta\color{stepMeta}#1: read API documentation}}
\providecommand{\bpDep}[1]{\par\vspace{0.6pt}\noindent%
  {\figFontTraj\color{chipGoalFill}$\downarrow$~observation dependency: #1}}
\providecommand{\bpNoDep}[1]{\par\vspace{0.6pt}\noindent%
  {\figFontTraj\color{chipRestFill}$\downarrow$~no observation dependency: #1}}
\providecommand{\bpFail}[1]{\par\vspace{0.6pt}\noindent%
  {\figFontTraj\color{stepMeta}$\downarrow$~#1}}
\providecommand{\bpOver}[1]{\par\vspace{0.6pt}\noindent%
  {\figFontTraj\color{chipRestFill}$\times$~over-fusion: #1}}
\providecommand{\bpEnd}[1]{\par\vspace{1.2pt}\noindent{\figFontTraj\bfseries #1}}

\begin{figure}[t]
\centering
\noindent{\setlength{\fboxsep}{4pt}\fbox{\parbox{\dimexpr\textwidth-10pt\relax}{\figFontTask
\textit{\textbf{Task:}}~I have received the weekly work meeting schedule from my manager via
email. Add an alarm to my phone for every meeting 5 minutes before the scheduled time. The
alarms should repeat weekly on that day, labeled as per meeting name, and have 5 minutes of
snooze.}}}

\vspace{4pt}
\begin{minipage}[t]{0.335\textwidth}\raggedright
{\figFontLane \Baselinename{}} {\figFontMeta\color{stepMeta}--- 20 steps, passes}
\bpDocs{Steps 1--5}
\bpStep{6}{supervisor.show\_account\_passwords}
\bpNoDep{picks the phone password by the app the task names}
\bpStep{7}{phone.login(\allowbreak phone\_number=...) \textrightarrow{} error}
\bpFail{after a failed call: counted neither way}
\bpStep{8}{phone.login}
\bpNoDep{passes the token on}
\bpStep{9}{phone.search\_contacts(\allowbreak relationship='manager')}
\bpNoDep{step 10 logs in to Gmail, which needs nothing from the contact}
\bpStep{10}{gmail.login}
\bpNoDep{passes the token on}
\bpStep{11}{gmail.show\_inbox\_threads(\allowbreak subject=...) \textrightarrow{} error}
\bpDocs{Step 12}
\bpStep{13}{gmail.show\_inbox\_threads}
\bpDep{which of the five threads found holds the schedule: 47824}
\bpStep{14}{gmail.show\_thread}
\bpDocs{Step 15}
\bpStep{16--19}{phone.create\_alarm, one meeting per step}
\bpNoDep{four stops through step 20, each after a step that prints nothing to observe}
\bpStep{20}{supervisor.complete\_task}
\end{minipage}\hfill
\begin{minipage}[t]{0.315\textwidth}\raggedright
{\figFontLane AggFuse} {\figFontMeta\color{stepMeta}--- 9 steps, fails}
\bpProse{1--8}{five attempts at the whole task in one block, each raising an error (APIs that do not exist, a missing access token, a wrong parameter name); steps 4, 6 and 8 read the documentation}
\bpStep{9}{passwords, logins, show\_inbox\_threads, show\_thread, line.split(","), create\_alarm, complete\_task}
\bpOver{assumes each line of the email it has not seen reads ``name, day, time''}
\bpEnd{\textrightarrow{} no line parses, so no alarm is created}
\end{minipage}\hfill
\begin{minipage}[t]{0.315\textwidth}\raggedright
{\figFontLane \systemname{} (Ours)} {\figFontMeta\color{stepMeta}--- 7 steps, passes}
\bpDocs{Steps 1--3}
\bpStep{4}{show\_account\_passwords, gmail.login, phone.login, gmail.show\_inbox\_threads}
\bpDep{which of the 46 threads found holds the schedule: 47824, ``Schedule for Weekly Meetings''}
\bpStep{5}{gmail.show\_thread}
\bpDep{what the email lists, such as ``Quality Assurance and Testing Roundtable =\textgreater{} Monday @ 13:00''}
\bpStep{6}{phone.create\_alarm for each meeting, supervisor.complete\_task \textrightarrow{} error}
\bpFail{after a failed call (the weekday must be lower-case): counted neither way}
\bpStep{7}{phone.create\_alarm for each meeting, supervisor.complete\_task}
\end{minipage}
\caption{Where each agent stops on one AppWorld \textsc{test\_challenge} task (Gemini-2.5-Pro), read by hand. Arrows mark stops between tool-calling steps by whether the next step has an observation dependency (Section~\ref{subsec:obs_dep}), grey ones follow a failed call, and a cross marks an over-fusion. Stops next to documentation reads are unmarked. The task is one of $16$ in this split that \baselinename{} and \systemname{} both pass while \baselinename{} under-fuses at least twice between tool-calling steps and \systemname{} never does, stopping there at least once on an observation dependency; AggFuse fails $11$ of them. The detector of Appendix~\ref{app:odv} agrees with each mark, and \systemname{} costs $21.4\%$ less than \baselinename{}.}
\label{fig:boundary_case}
\end{figure}

\clearpage
\section{Benchmark Implementation Details}
\label{app:benchmark_details}

\subsection{Tool Output Schemas Missing from the MCP-Universe Wrappers}
\label{app:output_schema_aug}

The MCP-Universe tool descriptions specify input arguments only, and several wrappers reshape
what the provider returns (renaming fields, or wrapping the payload in a JSON string), so an
agent relying on the provider's native schema indexes into fields that never arrive. We add
to each affected description a \texttt{Returns:} block giving the structure the wrapper
actually returns, taken from the provider's own specification; the change is
documentation-only and applied identically to every compared method.

\rev{When these blocks are removed, only AggFuse loses accuracy (Table~\ref{tab:schema_ablation}).
We ran \baselinename{}, AggFuse, and \systemname{} with Gemma-4-31B on the four domains twice on
the same day, with and without the \texttt{Returns:} blocks, and compare the two runs of each
method task by task. AggFuse loses $36.9$~pp of AE on \textsc{Financial Analysis} and $15.1$~pp
on \textsc{Location Navigation}. Its code uses tool outputs before observing them, and on
\textsc{Location Navigation} it raises an exception in $31$ of $35$ tasks without the blocks,
against $1$ with them. For \systemname{} and \baselinename{} the 95\% interval of the change
includes zero on the four domains. \systemname{} observes more instead: on
\textsc{Financial Analysis} and \textsc{Location Navigation} its cost rises by $38\%$ and
$34\%$, to $3.95$ and $7.45$~m\$ per task against $3.96$ and $7.21$ for \baselinename{}, while
it takes $2.4$ and $4.9$ steps per task against $3.7$ and $6.5$. On
\textsc{Repository Management} and \textsc{3D Design} the three methods get cheaper without the
blocks, which add about $5.9$k and $0.4$k tokens to each prompt there.}

\begin{table}[ht]
\small
\centering
\setlength{\tabcolsep}{3pt}
{\revcolor %
\begin{tabular}{ll rr r@{\hspace{4pt}}l rr}
\toprule
 & & \multicolumn{2}{c}{AE (\%)} & \multicolumn{2}{c}{$\Delta$AE (pp)} & \multicolumn{2}{c}{$\Delta$ (\%)} \\
\cmidrule(lr){3-4}\cmidrule(lr){5-6}\cmidrule(lr){7-8}
Domain & Method & With & Without & & 95\% CI & Cost & Steps \\
\midrule
\textsc{Financial}    & \Baselinename{} & 74.9 & 75.8 & $+0.9$ & [$-9.1$, $+10.9$] & $+10$ & $+6$ \\
                      & AggFuse         & 70.2 & 33.3 & {\bfseries\boldmath $-36.9$} & {\bfseries\boldmath [$-51.9$, $-22.5$]} & $+19$ & $+35$ \\
                      & \systemname{}   & 77.4 & 80.8 & $+3.4$ & [$-7.5$, $+15.0$] & $+38$ & $+6$ \\
\cmidrule(lr){2-8}
\textsc{Location}     & \Baselinename{} & 86.1 & 86.1 & 0.0 & [$-4.4$, $+3.9$] & $+7$ & $+9$ \\
                      & AggFuse         & 81.9 & 66.7 & {\bfseries\boldmath $-15.1$} & {\bfseries\boldmath [$-22.5$, $-8.3$]} & $+383$ & $+249$ \\
                      & \systemname{}   & 86.1 & 85.3 & $-0.8$ & [$-4.2$, $+2.3$] & $+34$ & $+34$ \\
\cmidrule(lr){2-8}
\textsc{Repository}   & \Baselinename{} & 62.2 & 59.0 & $-3.2$ & [$-12.3$, $+4.2$] & $-27$ & $-4$ \\
                      & AggFuse         & 48.8 & 43.7 & $-5.1$ & [$-12.4$, $+2.6$] & $-22$ & 0 \\
                      & \systemname{}   & 62.4 & 59.8 & $-2.6$ & [$-9.4$, $+4.2$] & $-10$ & $-20$ \\
\cmidrule(lr){2-8}
\textsc{3D Design}    & \Baselinename{} & 60.5 & 60.5 & 0.0 & [$-10.5$, $+10.5$] & $-7$ & $-2$ \\
                      & AggFuse         & 60.5 & 55.3 & $-5.3$ & [$-15.8$, $+5.3$] & $-28$ & $-23$ \\
                      & \systemname{}   & 65.8 & 60.5 & $-5.3$ & [$-13.2$, 0.0] & $-13$ & $-16$ \\%
 
\bottomrule
\end{tabular}}
\caption{\rev{AE (\%) on MCP-Universe with and without the \texttt{Returns:} blocks, Gemma-4-31B. $\Delta$ is without minus with, paired by task, with a 95\% bootstrap interval over tasks; cost and steps change in \% of the with-blocks run. Bold marks the two differences whose interval excludes zero (Holm-adjusted sign-flip permutation test over the twelve rows, $p < 0.01$). Both runs of a method ran on the same day because two domains query live services, so the with-blocks column is a measurement separate from Table~\ref{tab:per_config}.}}
\label{tab:schema_ablation}
\end{table}

\subsection{Backbone Configuration}
\label{app:backbone_config}

The two proprietary backbones are \texttt{gemini-2.5-pro} (Google) and
\texttt{gpt-5-2025-08-07} with \texttt{reasoning\_effort=medium} (OpenAI), both accessed
through their providers' paid APIs; the two open-weight backbones are the checkpoints
\texttt{google/gemma-4-31B-it} and \texttt{Qwen/Qwen3.6-27B}.
Decoding is fixed per backbone and identical across the compared methods and both
benchmarks: Gemini-2.5-Pro is greedy (\texttt{temperature}=0), the two open-weight
backbones use \texttt{temperature}=0.6 in thinking mode, and GPT-5
uses \texttt{temperature}=1, the only value its API accepts. The one exception is the
\textsc{Web Search} score quoted in Section~\ref{sec:setup}, which comes from an earlier
Gemini-2.5-Pro run at \texttt{temperature}=1.

\subsection{Step Limits and Context Window}
\label{app:step_limits}

The compared methods share one per-task step limit: 40 steps on AppWorld, and on
MCP-Universe 20 on \textsc{Financial Analysis} and \textsc{3D Design}, 50 on
\textsc{Location Navigation}, and 40 on \textsc{Repository Management}. These match the
benchmarks' current defaults except on \textsc{Location Navigation} and
\textsc{Repository Management}, where MCP-Universe allows 20 steps. The higher limits
favor the methods that take more steps, not \systemname{}: truncating the recorded runs
at 20 steps would lower ACON, Chain-of-Draft, ReAct, and TALE-EP by 2.1--10.7 points on
these two domains and \baselinename{} by 11.0 points on Qwen3.6-27B
\textsc{Repository Management}, against at most 3.6 for \systemname{}. The open-weight
backbones are served with a context window of 131{,}072 tokens, and the API backbones use
the full window their providers offer. A task that does not finish within its step limit,
or whose conversation outgrows the context window, is scored zero.

\subsection{Other Harness Settings}
\label{app:harness_differences}

Beyond the tool output schemas of Appendix~\ref{app:output_schema_aug} and the step limits
of Appendix~\ref{app:step_limits}, the harness used for every reported run, including our
changes to the released benchmarks, is documented in our released code so that the results
can be reproduced; it is the same for every compared method.

\subsection{API Expenditure}
\label{app:api_expenditure}

Aggregating the per-call usage logs emitted by the benchmark harness for the API-backbone runs of this study (AppWorld \textsc{test\_normal} and \textsc{test\_challenge} and the four MCP-Universe domain suites under Gemini-2.5-Pro and GPT-5, covering \baselinename{}, AggFuse, and \systemname{}, plus per-step budget variants that this paper does not report), provider-billed API expenditure was approximately USD~1{,}240 across $\sim$83k LLM calls and $\sim$49M hidden reasoning tokens.
The training-free baselines of Section~\ref{sec:evaluation} ran on the locally served open-weight backbone and incurred no provider billing.
Including the full research process (exploratory prompt ablations, superseded agent variants, and re-runs after pipeline fixes), cumulative API expenditure was approximately USD~3{,}950 across $\sim$284k LLM calls and $\sim$145M hidden reasoning tokens.
These figures are raw per-call provider billing, which is larger than the cached-history token accounting used for the cost comparisons in Section~\ref{sec:evaluation}.
We did not train or fine-tune any models; API backbones are inference-only.

\end{document}